\documentclass[10pt,twocolumn,letterpaper]{article}

\usepackage[pagenumbers]{cvpr} %

\definecolor{dgreen}{RGB}{0,150,0}
\definecolor{gray}{RGB}{127,127,127}
\definecolor{orange}{RGB}{255,120,0}

\newif\ifdraft
\draftfalse

\usepackage{times}
\usepackage[T1]{fontenc}
\usepackage{graphicx,amsmath,amssymb,booktabs,array,tabularx,multirow}
\usepackage[table]{xcolor}
\newcolumntype{L}[1]{>{\hsize=#1\hsize\raggedright\arraybackslash}X}
\newcolumntype{C}[1]{>{\hsize=#1\hsize\centering\arraybackslash}X}

\usepackage{xr-hyper}
\makeatletter
\ifdefined\paperonly
    \AtEndPreamble{\externaldocument[external-]{main}}
    \newcommand{\suppref}[1]{Suppl.\cref*{external-#1}}
    \newcommand{\mainref}[1]{\cref*{#1}}
\else\ifdefined\supplementonly
    \AtEndPreamble{\externaldocument[external-]{main}}
    \newcommand{\suppref}[1]{Suppl.\cref*{#1}}
    \newcommand{\mainref}[1]{\cref*{external-#1}}
    \@namedef{anysyn@skip@tex/abstract}{}\@namedef{anysyn@skip@tex/intro}{}\@namedef{anysyn@skip@tex/related}{}
    \@namedef{anysyn@skip@tex/method}{}\@namedef{anysyn@skip@tex/exp}{}\@namedef{anysyn@skip@tex/conclusion}{}
    \AtBeginDocument{%
        \let\maketitle\relax
        \let\anysyn@input\input
        \def\anysyn@binput#1{\ifcsname anysyn@skip@#1\endcsname\else\anysyn@input{#1}\fi}%
        \def\input{\@ifnextchar\bgroup\anysyn@binput\anysyn@input}%
        \let\AnySynBibliography\bibliography
        \renewcommand{\bibliography}[1]{\gdef\AnySynBibFiles{#1}}}
\else
    \newcommand{\suppref}[1]{Suppl.\cref*{#1}}
    \newcommand{\mainref}[1]{\cref*{#1}}
\fi\fi
\makeatother
\newcommand{\nmod}{K}
\newcommand{\imod}{k}
\newcommand{\datadist}{p}
\newcommand{\bm}{\mathbf{m}}
\newcommand{\bM}{\mathbf{M}}

\newcommand{\bbM}{\bar{\bM}}
\newcommand{\bH}{\mathbf{H}}
\newcommand{\bQ}{\mathbf{Q}}
\newcommand{\bV}{\mathbf{V}}
\newcommand{\bB}{\mathbf{B}}
\newcommand{\bG}{\mathbf{G}}

\newcommand{\beps}{\boldsymbol{\epsilon}}

\newcommand{\encoder}{\mathcal{E}}
\newcommand{\backboneparams}{\theta}
\newcommand{\adapterparams}{\phi}
\newcommand{\flowtime}{\tau}
\newcommand{\ispat}{i}
\newcommand{\ibatch}{b}
\newcommand{\nrep}{d}
\newcommand{\flowloss}{\mathcal{L}}
\newcommand{\sampleloss}{\ell}
\newcommand{\headwidth}{d_{\mathrm{h}}}
\newcommand{\softmax}{\operatorname{softmax}}
\newcommand{\xattn}{\operatorname{Attn}}

\ifdraft
  \newcommand{\JC}[1]{{\color{red}{\bf JC: #1}}}
  \newcommand{\jc}[1]{{\color{red} #1}}
  \newcommand{\NB}[1]{{\color{dgreen}{\bf NB: #1}}}

  \newcommand{\GL}[1]{{\color{orange}{\bf GL: #1}}}
  
  \newcommand{\HS}[1]{{\color{blue}\textbf{HS: }#1}}
  
\else
  \newcommand{\JC}[1]{}
  \newcommand{\jc}[1]{#1}
  \newcommand{\NB}[1]{}
  
  \newcommand{\GL}[1]{}
  
  \newcommand{\HS}[1]{}
  
\fi

\newcommand{\bA}{\mathbf{A}}

\newcommand{\bK}{\mathbf{K}}

\newcommand{\bu}{\mathbf{u}}
\newcommand{\bv}{\mathbf{v}}

\newcommand{\be}{\mathbf{e}}

\newcommand{\bz}{\mathbf{z}}

\newcommand{\parag}[1]{\vspace{-3mm}\paragraph{#1}}

\definecolor{cvprblue}{rgb}{0.21,0.49,0.74}
\usepackage[pagebackref,breaklinks,colorlinks,allcolors=cvprblue]{hyperref}
\usepackage{titletoc} %

\def\confName{CVPR}
\def\confYear{2027}

\title{AnySyn: Making Unimodal Generators Any-to-Any Multimodal\\from Partially Observed Modalities}

\author{
Guangyuan Li$^{1,2}$\thanks{Equal contribution.} \quad
Hongze Song$^{3}$\footnotemark[1]\kern.30em\thanks{Most of the work was done during an Aalto Science Institute (AScI) research internship at ELLIS Institute Finland and Aalto University.} \quad
Shengbo Gao$^{1,2}$ \quad
Tianming Du$^{1,2}$ \quad
Shuai Ke$^{4}$ \\
Yifan Li$^{5}$ \quad
Wei Zhao$^{5}$ \quad
Zhiming Cui$^{6}$ \quad
Jiancheng Yang$^{1,2}$\thanks{\raggedright Corresponding author: \href{mailto:jiancheng.yang@aalto.fi}{jiancheng.yang@aalto.fi}.} \\[0.5em]
{\normalsize
$^{1}$ELLIS Institute Finland \quad
$^{2}$Aalto University \quad
$^{3}$Shanghai Jiao Tong University \quad
$^{4}$University of Helsinki} \\
{\normalsize
$^{5}$The Second Xiangya Hospital \quad
$^{6}$ShanghaiTech University}
}

\makeatletter
\patchcmd{\@maketitle}{\vspace*{24pt}}{\vspace*{16pt}}{}{}
\patchcmd{\@maketitle}{\vspace*{12pt}}{\vspace*{8pt}}{}{}
\makeatother
\begin{document}
\maketitle
\begingroup
\patchcmd{\abstract}{\vspace*{12pt}}{\vspace*{6pt}}{}{}
\renewcommand{\endabstract}{\par}
\begin{abstract}
Clinical data are rarely complete across modalities. Sites follow different protocols and acquire only the sequences a clinical question needs. Each sample therefore observes only some modalities, and different datasets observe different ones. Prior methods cannot learn a joint model from such data. They train one generator per modality, require complete samples, or fix which modalities serve as inputs. We present AnySyn, which learns one joint generative model of all modalities from such partially observed data. The model performs any-to-any synthesis: given any subset of modalities, including the empty one, it generates the rest. AnySyn trains the joint model through its projections onto the modalities each sample observes. With lightweight modality attention layers, AnySyn reuses an existing unimodal generator, both its architecture and its pretrained weights, and thereby turns it into a joint multimodal one. On volumetric brain MRI, AnySyn learns 5 modalities from 2 large-scale datasets, MR-RATE and BraTS, in which no sample has all 5. It improves generation quality over independent unimodal generators and joint-modeling baselines, and a blinded user study with clinicians supports its realism. More importantly, it synthesizes modalities that a dataset never contains, such as SWI for BraTS and T1ce for MR-RATE. Its synthetic data also train brain-tumor segmentation better than those of other generators. Experiments on natural images indicate that it applies beyond medical imaging. Code and model weights are available through \url{https://github.com/HINTLab/AnySyn}.
\end{abstract}
\endgroup
\section{Introduction}
\label{sec:intro}

\begin{figure}[!t]
\centering
\includegraphics[width=\columnwidth]
{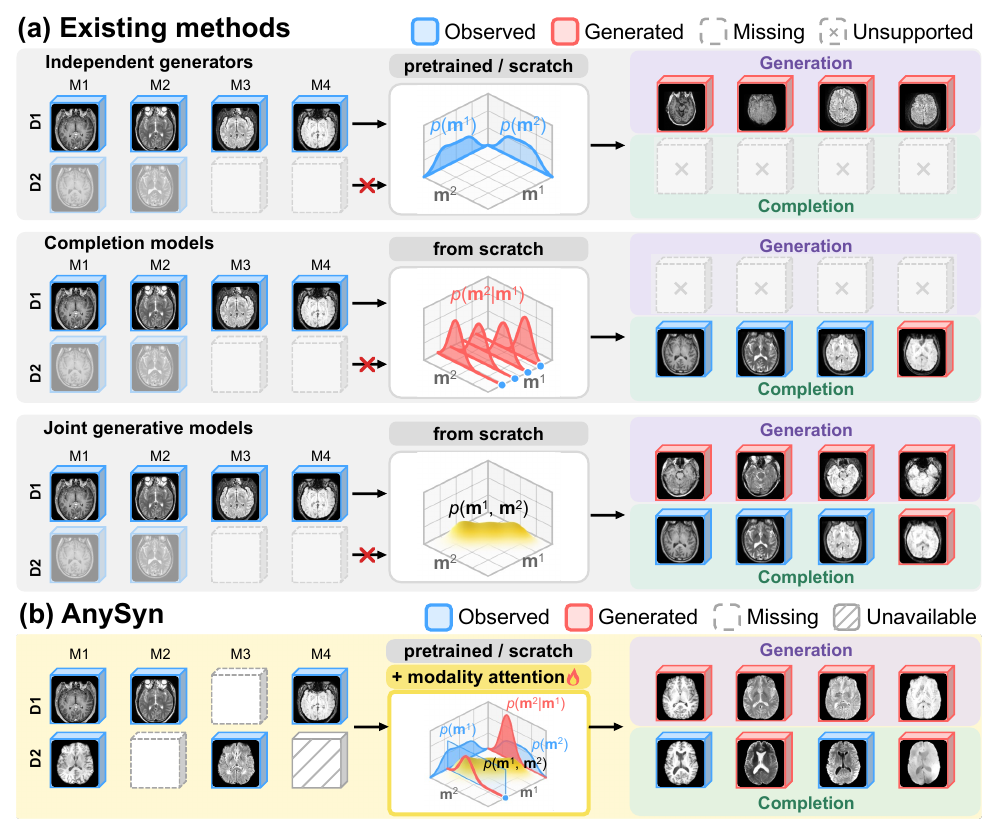}
\caption{Comparison between AnySyn and existing methods. (a) Existing methods need complete samples, and either learn only part of the distribution or train from scratch. (b) AnySyn learns the joint distribution from incomplete samples of several datasets and can use a pretrained backbone. A missing modality is absent from a sample. An unavailable modality is absent from the dataset.
}
\label{fig:teaser}
\vspace{-1.25em}
\end{figure}

Clinical imaging often combines several modalities, such as MRI sequences~\cite{menze2014multimodal}.
Yet a patient rarely has all of them. Protocols differ between sites and clinical questions, so each scan includes only the sequences its question requires.
Datasets thus differ in which modalities they cover, \eg, BraTS~\cite{menze2014multimodal,bakas2017advancing,baid2021rsna} has no SWI, and MR-RATE~\cite{forithmus2026mrrate} has no contrast-enhanced T1 (T1ce).
Multimodal synthesis addresses this problem through two tasks: Completion produces the missing modalities, and generation produces new samples.
Existing methods solve only part of it (\cref{fig:teaser}a).

Independent generators~\cite{zhao2026maisi,rombach2022high} produce one modality at a time, so the generated modalities do not show the same anatomy. Completion models~\cite{sharma2020missing,liu2023one,liu2026exploiting} produce the missing modalities from the observed ones, but they \jc{cannot generate new samples}. Joint generative models learn several modalities together and support both tasks. However, they are not specifically designed for volumetric medical imaging~\cite{sutter2021generalized,palumbo2023mmvae,bounoua2024multi,rojas2025diffuse,gan2026any2all} or need a condition, such as a segmentation mask~\cite{dorjsembe2024conditional}.
\jc{More importantly, completion and joint generative models, in their original form, need complete samples for training. When no sample contains all modalities, these methods have nothing to train on. Both also train from scratch rather than reuse an existing generator. We therefore ask whether one joint model can learn from partially observed samples, synthesize any modalities from any others, and reuse an existing unimodal generator.}

To answer this question, we propose \textbf{AnySyn}. The core idea is to learn one joint distribution over all modalities, which serves both tasks and all training samples (\cref{fig:teaser}b).
Generation draws all modalities from this distribution, and completion draws the missing ones from its conditional given the observed ones.
Both are cases of any-to-any synthesis. Its input is any subset, from none (generation) to all but one (completion).
A partially observed sample supervises the projection of the joint distribution onto its observed modalities, the marginal distribution over them.
To fit these projections, AnySyn excludes the unobserved modalities of each sample from the attention and the loss.
Thus, no complete sample is required, and datasets with different modalities train one model over all their modalities.
\jc{Modalities never observed together, such as SWI and T1ce, are related only through shared modalities.}

\jc{On the network side, training a 3D generator is costly, and strong unimodal ones, such as MAISI-v2~\cite{zhao2026maisi}, already exist. AnySyn reuses such a generator and makes it any-to-any multimodal.}
The generator processes each modality as one branch, and lightweight \emph{modality attention} layers connect the branches. The modalities thus exchange information during generation, so the generated modalities show the same anatomy. The pretrained generator stays frozen, and only the new layers are trained.
\jc{The same design can also be trained from scratch, at a higher FID (\cref{tab:unconditional-mri}).}

We apply AnySyn to volumetric brain MRI with the pretrained MAISI-v2~\cite{zhao2026maisi}. The resulting model supports any-to-any synthesis and learns from partially observed samples. In their original form, none of the compared baselines offers these capabilities together (\cref{tab:capabilities}).
Trained on MR-RATE and BraTS together, one model covers all five of their modalities, although neither dataset has all five. It then fills in the modality each dataset lacks. In a blinded user study, clinicians judge these volumes real more often than those of a joint baseline (57.5\% vs.\ 32.5\%).
Beyond these capabilities, AnySyn generates samples of higher quality than independent unimodal generators and joint generative models on both datasets, while its modalities remain consistent.
As training data for brain-tumor segmentation, its samples outperform those of other generators.
In completion, the same model is comparable to a model trained only for completion.
\jc{Finally, it also carries over to natural images.}

In summary, our contributions are:
\textit{(i)}~AnySyn learns one joint model of all modalities from partially observed samples, each supervising the projection onto its own observed modalities. The same model then serves generation, completion and every case in between.
\textit{(ii)}~Lightweight \emph{modality attention} layers turn an existing unimodal generator into a multimodal one at the network level, without changing its architecture or weights.
\textit{(iii)}~Extensive experiments show higher generation quality than the baselines, greater realism in a blinded user study, and synthetic data that better train tumor segmentation.
Most notably, AnySyn synthesizes the modality each dataset lacks.

\begin{figure*}[t]
\centering
\includegraphics[width=\textwidth]{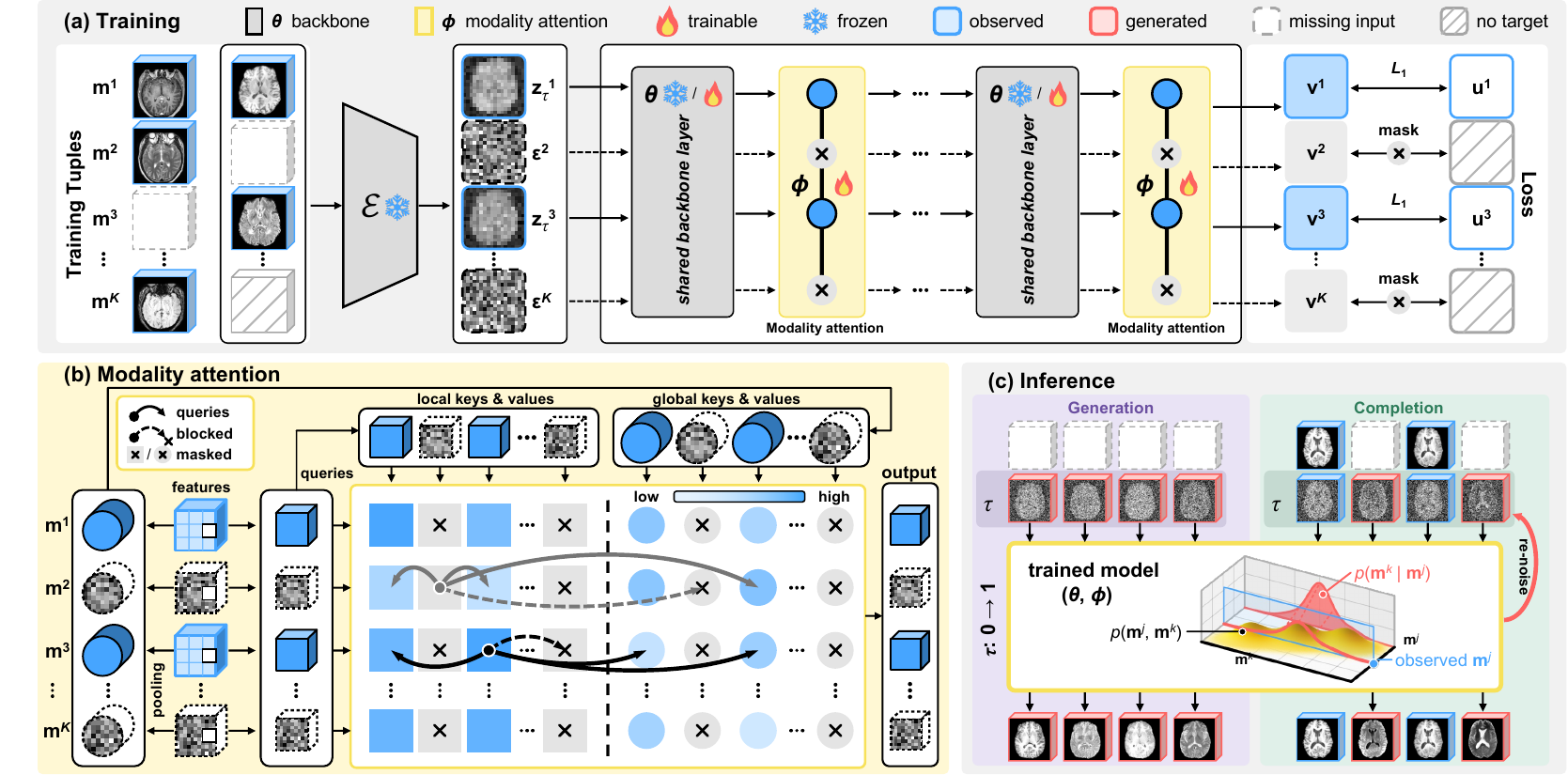}
\caption{
Overview of AnySyn. (a) A shared backbone ($\backboneparams$) processes each modality $\bm^{\imod}$ as one branch, and modality attention ($\adapterparams$) connects the branches. Unobserved modalities enter as noise and are masked from the attention and the loss. (b) The tokens of all modalities attend to one another and to global tokens of each modality. (c) One model generates all modalities from noise or completes the unobserved ones.
}
\label{fig:overview}
\end{figure*}
\section{Related Work}
\label{sec:related}

\paragraph{MRI Generators.}
Current 3D medical image generators are built on diffusion and flow models~\cite{ho2020denoising,lipman2023flow,rombach2022high}.
MAISI and MAISI-v2 are such generators, based on latent diffusion and rectified flow~\cite{guo2025maisi,zhao2026maisi}, and a released MAISI-v2 model covers brain MRI~\cite{nvidia2026nvgenerate}. It generates one sequence per sample, so independently sampled sequences do not show the same anatomy.
Methods that generate complete multimodal samples instead design a dedicated network.
Med-DDPM~\cite{dorjsembe2024conditional} generates the four BraTS sequences together, but only from a given segmentation mask.
Other methods generate multimodal 2D slices by stacking all modalities into the input of one network~\cite{akbar2024brain,gan2026any2all}.
Such networks are trained on complete samples and do not reuse a pretrained unimodal generator.
In contrast, modality attention layers turn such a generator into a multimodal one, keeping its architecture and pretrained weights.

\parag{MRI Completion Models.}
Different MRI sequences capture complementary tissue properties, so many clinical analyses rely on several sequences acquired together~\cite{menze2014multimodal,bjorkeli2025multi}, and missing sequences impair such analyses~\cite{liu2025consistency}.
Translation models map acquired sequences to a target one, for a fixed pair of contrasts~\cite{dar2019image} or as described by a text prompt~\cite{wang2025toward}, and learn conditional mappings rather than a joint distribution.
Completion methods train one network that maps any observed subset to the missing sequences, with GANs~\cite{sharma2020missing}, Transformers~\cite{liu2023one}, and diffusion models~\cite{meng2024multi,liu2026exploiting}.
Among them, CoPeDiT~\cite{liu2026exploiting} infers the missing pattern and completes 3D volumes with latent diffusion.
However, they are trained on complete samples with some sequences hidden as targets~\cite{sharma2020missing,liu2026exploiting}.
Partially observed samples are thus left unused, and datasets that observe different modalities cannot be combined.
Differently, AnySyn excludes the unobserved modalities of each sample from attention and the loss, so each sample supervises the projection of the joint distribution onto its observed modalities.

\parag{Joint Multimodal Generative Models.}
Joint generative models learn several modalities together and support both generation and completion.
Multimodal VAEs infer a shared latent variable from any observed subset~\cite{wu2018multimodal,sutter2021generalized}, but they trade sample quality against cross-modal coherence, which MMVAE+ mitigates with modality-specific latent subspaces~\cite{palumbo2023mmvae}.
Diffusion-based models improve sample quality.
MLD~\cite{bounoua2024multi} learns a joint diffusion model over the concatenated latents of modality-specific autoencoders, and Diffuse Everything~\cite{rojas2025diffuse} gives each modality its own noise level, so that one model covers joint and conditional generation.
In their original form, both are trained on complete samples, and neither adapts a pretrained unimodal generator.
Other joint models learn from partially observed data, but with separate networks per modality.
MDD~\cite{mayet2023multiple} feeds noise for unobserved modalities and duplicates the encoder and decoder per modality.
MUNI~\cite{yeo2026muni} and MUNITE~\cite{yeo2026munite} couple the modalities only through a shared latent variable, with one decoder per modality.
None makes an existing unimodal generator multimodal.
AnySyn instead shares one backbone, which can be a pretrained unimodal generator, and exchanges features in every modality attention layer.

\section{Method}
\label{sec:method}

\subsection{Problem Formulation}
Let $\bM=\{\bm^{1},\ldots,\bm^{\nmod}\}$ denote a complete multimodal sample, where $\bm^{\imod}$ is its data for modality $\imod$ and $\nmod$ is the number of modalities. Let $\bbM\subseteq\bM$ denote the unobserved modalities, which are missing from a sample or unavailable in its dataset. A sample then observes $\bM\setminus\bbM$, and it is partially observed when $\bbM\neq\varnothing$.

Any-to-any synthesis generates $\bbM$ from $\bM\setminus\bbM$ for any nonempty $\bbM$, and it covers two tasks. Generation observes no modality, so it draws a complete sample $\bM$ from the joint distribution $\datadist(\bM)$. Completion observes $\bM\setminus\bbM$ and samples $\bbM$ from the conditional distribution $\datadist(\bbM\mid\bM\setminus\bbM)$, where $\varnothing\subsetneq\bbM\subsetneq\bM$.

Both tasks and all training samples come from one distribution (\cref{fig:teaser} (b)). The conditional distribution is determined by $\datadist(\bM)$. A partially observed training sample follows the projection of $\datadist(\bM)$ onto its observed modalities, which is the marginal distribution $\datadist(\bM\setminus\bbM)$. Therefore, it is enough to learn $\datadist(\bM)$, and partially observed samples can be used to learn it.

\subsection{Joint Modeling}
To learn $\datadist(\bM)$, we propose \textbf{AnySyn} (\cref{fig:overview}).
AnySyn uses an existing unimodal generator as a shared backbone for all modalities.
Lightweight \emph{modality attention} layers then connect the modalities.

\parag{Shared Backbone.}
Each modality is represented as $\bz^\imod=\encoder(\bm^\imod)$, where $\encoder$ is a frozen pretrained encoder for latent-space generation or the identity mapping for image-space generation.
These representations must share spatial dimensions and channel count.
The backbone with parameters $\backboneparams$ is applied to each representation separately, so each modality forms one branch (\cref{fig:overview} (a)).
The generator therefore keeps its architecture and can keep its pretrained weights.

\parag{Modality Attention.}
Modality attention layers with parameters $\adapterparams$ are inserted into the backbone and exchange features across the branches (\cref{fig:overview} (b)).
At each spatial position $\ispat$, a layer groups one token from each modality into $\bH_\ispat$.
Since modalities are not always spatially aligned, it also uses global tokens $\bG$, one per modality, each averaged over all positions of that modality.
The tokens in $\bH_\ispat$ then attend to $\bH_\ispat$ and $\bG$, and the result is added back,
\begin{equation}
\widetilde{\bH}_\ispat=\bH_\ispat+\xattn(\bH_\ispat,\bG;\bB),
\label{eq:interaction}
\end{equation}
where $\bB$ is an additive attention mask that removes the tokens of unobserved modalities during training.
Each token thus attends to at most $2\nmod$ tokens, which keeps the layers lightweight.
The added term is initialized to zero, so each layer initially preserves the backbone features.
Layer details are given in \suppref{sec:locality}.

Without these layers, the branches are independent, and the model can only generate each modality separately.
With them, the prediction for each modality depends on the other modalities, so the model describes $\datadist(\bM)$ rather than separate distributions of single modalities.

\subsection{Training through Projections}
AnySyn trains the joint model through the projections of $\datadist(\bM)$. For each sample, it excludes the unobserved modalities from the attention and the loss, so partially observed samples train the same model as complete ones.

\parag{Training Process.}
We use flow matching as an example.
For each sample, we draw a shared time $\flowtime\in[0,1]$ and independent standard Gaussian noise $\beps^\imod$ for each modality. An unobserved modality uses this noise as input, while an observed modality combines the noise with its representation,
\begin{equation}
\bz_\flowtime^\imod=(1-\flowtime)\beps^\imod+\flowtime\bz^\imod.
\label{eq:path}
\end{equation}
Let $\bz_\flowtime$ collect these inputs.
The network jointly predicts velocities $\bv_{\backboneparams,\adapterparams}^\imod(\bz_\flowtime,\flowtime;\bB)$ for all modalities, and each observed modality has the target velocity $\bu^\imod=\bz^\imod-\beps^\imod$.
The loss of one sample is the L1 error over its observed modalities,
\begin{equation}
\sampleloss_\bB=\frac{1}{\nrep}\sum_{\imod:\,\bm^\imod\notin\bbM}
\big\|\bv^\imod_{\backboneparams,\adapterparams}(\bz_\flowtime,\flowtime;\bB)-\bu^\imod\big\|_1,
\label{eq:loss}
\end{equation}
where $\nrep$ is the number of elements in the representations of the observed modalities.
Training minimizes this loss over samples, noise, and times.
For adaptation, we freeze $\backboneparams$ and optimize $\adapterparams$. For training from scratch, we optimize both.

\parag{Target Distribution.}
Although AnySyn uses partially observed samples, the target distribution remains $\datadist(\bM)$.
All other network operations act within each modality, so the attention mask in \cref{eq:interaction} makes the predictions for the observed modalities independent of the unobserved inputs.
The loss in \cref{eq:loss} also excludes the unobserved outputs.
Hence $\sampleloss_\bB$ and its gradients depend only on the observed data $\bM\setminus\bbM$.
The expected loss is therefore the same under $\datadist(\bM)$ and under the projection $\datadist(\bM\setminus\bbM)$.
\jc{We assume that samples observing a subset of modalities follow the projection onto it.}
Partially observed samples then supervise the projections of the same $\datadist(\bM)$, %
while complete samples supervise $\datadist(\bM)$ itself \jc{(derivation in \suppref{sec:locality})}.

\parag{Cross-Dataset Training.}
Since each partially observed sample supervises a projection of $\datadist(\bM)$, datasets with different but overlapping modalities can also be trained together.
We take the union of their modality sets and train with the same objective, so no sample needs to contain all modalities of the union. We evaluate this setting on MR-RATE~\cite{forithmus2026mrrate} and BraTS~\cite{menze2014multimodal,bakas2017advancing,baid2021rsna} in \cref{sec:cross-dataset}.

\subsection{Any-to-Any Inference}
The same learned distribution serves both tasks at inference (\cref{fig:overview} (c)), since $\datadist(\bM)=\datadist(\bbM\mid\bM\setminus\bbM)\,\datadist(\bM\setminus\bbM)$.
Both tasks therefore share one procedure, in which any subset of modalities, including the empty one, can be observed.
We set $\bB=0$, so all modalities attend to one another.

We encode the observed data $\bM\setminus\bbM$ and initialize the representations of $\bbM$ with independent Gaussian noise.
We then integrate the velocity field $\mathrm{d}\bz_\flowtime^\imod/\mathrm{d}\flowtime=\bv^\imod_{\backboneparams,\adapterparams}(\bz_\flowtime,\flowtime;0)$ of the unobserved modalities from noise to data.
At each step, we re-noise the observed representations to the current time with \cref{eq:path}, so they act as the condition.
Finally, we decode the generated representations and combine them with the observed data.
Generation is the case with no observed modality, where every modality starts from noise and nothing is re-noised.
Sampling details are in \suppref{sec:table-protocol-notes}.

\section{Experiments}
\subsection{Setup}
\label{sec:experimental-setup}
\paragraph{Data.}
We focus our evaluation on multimodal synthesis in medical imaging, using volumetric MRI from MR-RATE~\cite{forithmus2026mrrate} and BraTS~\cite{menze2014multimodal,bakas2017advancing,baid2021rsna}. 
MR-RATE contains T1-weighted (T1w), T2-weighted (T2w), fluid-attenuated inversion recovery (FLAIR), and susceptibility-weighted (SWI) images, with partially observed modalities. To ensure sufficient spatial resolution, we exclude studies whose reference grid has voxel spacing above $2$ mm along any axis. We also exclude magnetic resonance angiography (MRA), which is available in only $161$ studies. Following the official patient-level split, we retain $37{,}302$, $1{,}496$, and $2{,}320$ complete samples for training, validation, and testing after filtering. AnySyn also uses $6{,}327$ partially observed training samples.
BraTS provides complete samples with T1w, contrast-enhanced T1w (T1ce), T2w, and FLAIR images. It also contains tumor masks, allowing us to evaluate joint image-mask generation and downstream segmentation. For these tasks, we use the $1{,}251$ annotated cases from the official training set, with a patient-level split of $951$ training, $60$ validation, and $240$ test cases. 
Preprocessing details of both datasets are provided in \suppref{sec:mri-preprocessing}.

Beyond medical imaging, we examine the applicability of AnySyn to other modality types through four 2D vision benchmarks. Hypersim~\cite{roberts2021hypersim} provides rendered RGB images paired with depth, surface normals, and albedo.
Taskonomy~\cite{zamir2018taskonomy} provides real RGB images paired with depth, surface normals, and reshading. PolyMNIST~\cite{sutter2021generalized} provides five views that share a digit label but are not spatially aligned. 
To cover the aligned setting, we construct AlignMNIST by rendering each MNIST~\cite{lecun1998gradient} digit in four colors on CIFAR-10~\cite{krizhevsky2009learning} background crops. The digit retains the same shape and position.
To evaluate learning from partially observed data, we hide some modalities in selected training samples from the 2D benchmarks. 
Hypersim has $8{,}451$ complete and $10{,}714$ incomplete training samples; Taskonomy has $9{,}324$ complete and $9{,}841$ incomplete training samples; PolyMNIST and AlignMNIST each have $30{,}000$ complete and $30{,}000$ incomplete training samples.
Validation and test samples remain complete.
Details are provided in \suppref{sec:2d-data-settings}.

\begin{table}[t]
\centering
\caption{Capabilities of the original methods (\checkmark: yes; $\times$: no). Joint generation generates all modalities while modeling their dependencies. Completion uses observed modalities to generate missing ones. Incomplete data means joint training on samples with missing modalities. Adaptation reuses a pretrained generator for multimodal synthesis by updating a small set of parameters. Indep.: independent generators (MAISI-v2/U-Net); DE: Diffuse Everything. Baseline implementation details are provided in \cref{sec:experimental-setup}.}
\label{tab:capabilities}
\begingroup
\footnotesize
\setlength{\tabcolsep}{1.5pt}
\renewcommand{\arraystretch}{1.16}
\newcommand{\caphead}[1]{\raisebox{-0.5\height}{\shortstack{#1}}}
\begin{tabular*}{\columnwidth}{@{\extracolsep{\fill}}l*{4}{>{\centering\arraybackslash}p{0.18\columnwidth}}@{}}
\toprule
\caphead{Method} & \caphead{Joint\\generation} & \caphead{Completion} & \caphead{Incomplete\\data} & \caphead{Adaptation} \\
\midrule
Indep.~\cite{zhao2026maisi,rombach2022high} & $\times$ & $\times$ & $\times$ & $\times$ \\
MoPoE~\cite{sutter2021generalized} & \checkmark & \checkmark & $\times$ & $\times$ \\
MMVAE+~\cite{palumbo2023mmvae} & \checkmark & \checkmark & $\times$ & $\times$ \\
MLD~\cite{bounoua2024multi} & \checkmark & \checkmark & $\times$ & $\times$ \\
DE~\cite{rojas2025diffuse} & \checkmark & \checkmark & $\times$ & $\times$ \\
AnySyn & \checkmark & \checkmark & \checkmark & \checkmark \\
\bottomrule
\end{tabular*}
\endgroup
\vspace{-1em}
\end{table}

\parag{Implementation.}
We compare three AnySyn variants: training only the modality attention layers with a frozen pretrained backbone (AnySyn); this adaptation using only complete samples (AnySyn$^{\S}$); and training the backbone and the modality attention layers from scratch (AnySyn$^{\ddagger}$). AnySyn and AnySyn$^{\ddagger}$ use all available samples.
These variants use the MAISI-v2 architecture~\cite{zhao2026maisi} for MRI and a U-Net~\cite{rombach2022high} for 2D \jc{data}. 
\jc{For 2D adaptation, we pretrain the U-Net on single-modality samples of each training set.}

We compare AnySyn with the baselines in \cref{tab:capabilities}. Independent generators (Indep.) use pretrained MAISI-v2~\cite{zhao2026maisi} weights for MR-RATE, fine-tuned weights for BraTS, and a modality-conditioned U-Net~\cite{rombach2022high} trained from scratch on each 2D benchmark.
MLD~\cite{bounoua2024multi}, MoPoE~\cite{sutter2021generalized}, MMVAE+~\cite{palumbo2023mmvae}, and Diffuse Everything (DE)~\cite{rojas2025diffuse} are joint generative models trained from scratch.
For completion, we additionally evaluate the independent generators with masked conditional training (Indep. M.) and CoPeDiT~\cite{liu2026exploiting}.
For cross-dataset comparisons, we adapt MLD, DE, MoPoE, and MMVAE+ to partially observed samples by using the observed modalities as inputs and supervising only observed targets. 
AnySyn, Indep., and MLD sample with $30$ Euler steps, DE with $50$ Heun steps, and CoPeDiT with $200$ DDIM steps. In completion, AnySyn and MLD use the same resampling~\cite{lugmayr2022repaint} ($2$ repeats) and reconstruction guidance (weight $0.20$). The other baselines take the observed modalities as clean inputs, as in their papers, and therefore need neither.
Details are provided in \suppref{sec:table-protocol-notes}.

\parag{Metrics.}
We evaluate unconditional generation using Fr\'echet Inception distance (FID)~\cite{heusel2017gans}, precision (P), and recall (R)~\cite{kynkaanniemi2019improved}.
Completion uses structural similarity (SSIM)~\cite{wang2004image} and peak signal-to-noise ratio (PSNR)~\cite{huynh2008scope} for MRI and RGB, depth accuracy $\delta_1$, and mean angular error (mAE) for surface normals~\cite{eigen2015predicting}.
Digit coherence (Coh)~\cite{sutter2021generalized} evaluates consistency through digit labels.
For MRI and indoor scenes, we introduce Matching Coherence (MCoh) to assess cross-modal consistency using paired embedding correlations normalized by real-data correlations (\suppref{sec:consistency}).
Downstream evaluation uses Dice~\cite{dice1945measures} for tumor segmentation and $\delta_1$/mAE for depth/normal prediction.
Further evaluation settings are provided in \suppref{sec:metric-sensitivity}.

\begin{table}[!tbp]
\centering
\caption{Unconditional joint generation on MR-RATE and BraTS. FID, precision (P), and recall (R) are averaged over four MRI sequences. MCoh measures cross-modal consistency relative to real data. 
AnySyn$^{\ddagger}$ is trained from scratch; AnySyn$^{\S}$ restricts adaptation to complete samples.
Among the generators, best results are \colorbox{red!25}{\textbf{bold}} with red shading, and second-best results are \textbf{bold} only.}
\label{tab:unconditional-mri}
\fontsize{7}{8.4}\selectfont
\setlength{\tabcolsep}{1.5pt}
\renewcommand{\arraystretch}{1.12}
\begin{tabular*}{\columnwidth}{@{\extracolsep{\fill}}lcccccccc@{}}
\toprule
\multirow{2}{*}{Method} & \multicolumn{4}{c}{MR-RATE} & \multicolumn{4}{c}{BraTS} \\
\cmidrule(lr){2-5}\cmidrule(lr){6-9}
 & FID$\downarrow$ & P(\%)$\uparrow$ & R(\%)$\uparrow$ & MCoh$\uparrow$ & FID$\downarrow$ & P(\%)$\uparrow$ & R(\%)$\uparrow$ & MCoh$\uparrow$ \\
\midrule
Real data & 7.44 & 75.54 & 78.13 & 1.00 & 7.77 & 81.68 & 79.83 & 1.00 \\
\midrule
Indep.~\cite{zhao2026maisi} & 114.15 & 15.37 & 15.69 & 0.04 & 114.86 & 40.97 & 21.38 & 0.00 \\
MLD~\cite{bounoua2024multi} & 108.33 & 69.57 & 25.82 & \cellcolor{red!25}\textbf{1.03} & 78.29 & 84.38 & 18.50 & \textbf{1.00} \\
MoPoE~\cite{sutter2021generalized} & 248.29 & 3.15 & 0.00 & 0.39 & 276.90 & 1.25 & 0.00 & 0.51 \\
MMVAE+~\cite{palumbo2023mmvae} & 225.47 & 3.58 & 0.00 & 0.56 & 235.44 & 0.06 & 0.00 & 0.61 \\
DE~\cite{rojas2025diffuse} & 280.83 & 13.80 & 0.29 & 0.07 & 141.69 & 37.98 & 4.23 & 0.97 \\
\midrule
AnySyn & \cellcolor{red!25}\textbf{52.71} & \textbf{70.14} & \cellcolor{red!25}\textbf{49.35} & 0.99 & \cellcolor{red!25}\textbf{48.46} & \cellcolor{red!25}\textbf{88.59} & \textbf{31.94} & \cellcolor{red!25}\textbf{1.01} \\
AnySyn$^{\ddagger}$ & 63.98 & \cellcolor{red!25}\textbf{72.97} & 41.56 & \textbf{1.00} & \textbf{56.65} & \textbf{87.90} & \cellcolor{red!25}\textbf{32.72} & \textbf{1.00} \\
AnySyn$^{\S}$ & \textbf{52.91} & 68.29 & \textbf{48.79} & 0.98 & \cellcolor{red!25}\textbf{48.46} & \cellcolor{red!25}\textbf{88.59} & \textbf{31.94} & \cellcolor{red!25}\textbf{1.01} \\
\bottomrule
\end{tabular*}
\vspace{-1.5em}
\end{table}

\subsection{MRI Synthesis}
\label{sec:mri-synthesis}
\paragraph{Unconditional Generation.}
\cref{tab:unconditional-mri} shows that AnySyn improves generation performance over the compared baselines on both MRI datasets, while maintaining cross-modal consistency with high MCoh values. The results across the variants also highlight the effectiveness of pretrained adaptation: AnySyn optimizes only the modality attention layers and achieves lower FID than AnySyn$^{\ddagger}$ trained from scratch. Using partially observed samples further improves performance on MR-RATE compared with AnySyn$^{\S}$. Per-modality generation results are provided in \suppref{tab:unconditional-mri-dense}.

In contrast, DE shows markedly weaker generation performance on MR-RATE than on BraTS, with MCoh dropping from 0.97 to 0.07. This failure persists across multiple training runs despite adjustments (\suppref{sec:table-protocol-notes}).

\begin{table}[!tbp]
\centering
\caption{MRI completion with two missing modalities, averaged over all missing subsets. AnySyn$^{\ddagger}$ is trained from scratch; AnySyn$^{\S}$ restricts adaptation to complete samples. Within each column, best results are \colorbox{red!25}{\textbf{bold}} with red shading, and second-best results are \textbf{bold} only. Full results for one to three missing modalities are in \suppref{tab:completion-mri-full}.}
\label{tab:completion-mri}
\fontsize{8}{9.6}\selectfont
\setlength{\tabcolsep}{1.5pt}
\renewcommand{\arraystretch}{1.12}
\begin{tabular*}{\columnwidth}{@{\extracolsep{\fill}}lcccccc@{}}
\toprule
\multirow{2}{*}{Method} & \multicolumn{3}{c}{MR-RATE} & \multicolumn{3}{c}{BraTS} \\
\cmidrule(lr){2-4}\cmidrule(lr){5-7}
 & SSIM$\uparrow$ & PSNR$\uparrow$ & MCoh$\uparrow$ & SSIM$\uparrow$ & PSNR$\uparrow$ & MCoh$\uparrow$ \\
\midrule
Indep. M.~\cite{zhao2026maisi} & \cellcolor{red!25}\textbf{0.77} & \cellcolor{red!25}\textbf{20.36} & \cellcolor{red!25}\textbf{1.01} & \cellcolor{red!25}\textbf{0.87} & \cellcolor{red!25}\textbf{23.44} & \cellcolor{red!25}\textbf{1.00} \\
MoPoE~\cite{sutter2021generalized} & 0.69 & 19.23 & 0.97 & 0.79 & 19.90 & 0.85 \\
MMVAE+~\cite{palumbo2023mmvae} & 0.67 & 18.69 & 0.95 & 0.79 & 19.84 & 0.80 \\
MLD~\cite{bounoua2024multi} & 0.73 & 19.26 & \cellcolor{red!25}\textbf{1.01} & 0.84 & 21.37 & 0.98 \\
DE~\cite{rojas2025diffuse} & 0.22 & 10.94 & 0.20 & \cellcolor{red!25}\textbf{0.87} & \textbf{23.38} & \cellcolor{red!25}\textbf{1.00} \\
CoPeDiT~\cite{liu2026exploiting} & 0.55 & 14.87 & 0.72 & 0.62 & 11.16 & 0.01 \\
AnySyn & \textbf{0.75} & \textbf{19.62} & 0.99 & \textbf{0.86} & 21.92 & \textbf{0.99} \\
AnySyn$^{\ddagger}$ & \textbf{0.75} & 19.13 & \textbf{1.00} & \cellcolor{red!25}\textbf{0.87} & 22.74 & \cellcolor{red!25}\textbf{1.00} \\
AnySyn$^{\S}$ & \textbf{0.75} & 19.36 & 0.99 & \textbf{0.86} & 21.92 & \textbf{0.99} \\
\bottomrule
\end{tabular*}
\end{table}
\parag{Completion.} 
The same AnySyn checkpoints for unconditional generation also support completion from different observed subsets. In \cref{tab:completion-mri}, AnySyn outperforms most joint generative baselines in reconstruction with two missing modalities and is comparable to the masked conditional baseline Indep. M. Results across variants show that updating only the modality attention layers still yields performance competitive with training from scratch.
\jc{AnySyn thus supports both tasks (full results in \suppref{sec:mri-completion-results}).}

DE achieves competitive completion performance on BraTS but remains weak on MR-RATE. CoPeDiT performs poorly on MR-RATE and exhibits repeated tokenizer collapse during training on BraTS. The BraTS failures suggest that its reliance on a separately trained tokenizer can become a bottleneck for completion (\suppref{sec:additional-comparisons}).

\begin{table}[!tbp]
\centering
\caption{Cross-dataset MRI completion. We exclude FLAIR from MR-RATE training samples and T2w from BraTS training samples, while each modality remains available in the other dataset. Baseline adaptations are detailed in \suppref{sec:table-protocol-notes}. Within each column, best results are \textbf{bold}.}
\label{tab:incomplete-training}
\footnotesize
\setlength{\tabcolsep}{1.5pt}
\renewcommand{\arraystretch}{1.12}
\begin{tabular*}{\columnwidth}{@{\extracolsep{\fill}}lcccccc@{}}
\toprule
\multirow{2}{*}{Method}
 & \multicolumn{3}{c}{MR-RATE: FLAIR} & \multicolumn{3}{c}{BraTS: T2w} \\
\cmidrule(lr){2-4}\cmidrule(l){5-7}
 & SSIM $\uparrow$ & PSNR $\uparrow$ & MCoh $\uparrow$ & SSIM $\uparrow$ & PSNR $\uparrow$ & MCoh $\uparrow$ \\
\midrule
MoPoE~\cite{sutter2021generalized} & 0.69 & 12.03 & 0.03 & 0.72 & 17.49 & 0.60 \\
MMVAE+~\cite{palumbo2023mmvae} & 0.72 & 12.25 & -0.03 & 0.72 & 17.57 & 0.47 \\
MLD~\cite{bounoua2024multi} & 0.75 & 15.28 & 0.17 & 0.77 & 19.42 & 0.94 \\
DE~\cite{rojas2025diffuse} & 0.48 & 14.24 & 0.18 & 0.13 & 7.99 & 0.20 \\
AnySyn & \textbf{0.84} & \textbf{19.08} & \textbf{0.61} & \textbf{0.80} & \textbf{19.44} & \textbf{0.98} \\
\bottomrule
\end{tabular*}
\vspace{-1em}
\end{table}

\subsection{Cross-Dataset Synthesis}
\label{sec:cross-dataset}
We extend joint training to datasets with overlapping modalities. Using MR-RATE and BraTS, we evaluate synthesis of modalities absent from each source. Since no ground truth is available for T1ce in MR-RATE and SWI in BraTS, we evaluate these naturally missing modalities through a qualitative user study. For quantitative evaluation, we simulate missing modalities by excluding FLAIR from MR-RATE training and T2w from BraTS training.

\parag{Quantitative Evaluation.}
In \cref{tab:incomplete-training}, AnySyn consistently outperforms the joint-modeling baselines in reconstruction quality and cross-modal coherence. These results show that AnySyn can learn across datasets to synthesize modalities absent from each source's training data. The low MCoh scores on MR-RATE further show that the baselines struggle with this cross-dataset synthesis task.

\begin{table}[t]
\centering
\caption{MRI user study. Real (\%): percentage judged real among all responses (MR-RATE: T1ce; BraTS: SWI). Anat.: cross-modal anatomical consistency; Lesion: lesion consistency across sequences; Mask: agreement between the mask and visible lesion. The scores range from 1 to 4. Real T1ce and SWI references come from BraTS and MR-RATE, respectively. Among generators, best results are \textbf{bold}. Full results are provided in \suppref{sec:reader-study-protocol}.}
\label{tab:union-reader-study}
\footnotesize
\setlength{\tabcolsep}{1pt}
\renewcommand{\arraystretch}{1.12}
\begin{tabular*}{\columnwidth}{@{\extracolsep{\fill}}lcccccc@{}}
\toprule
\multirow{2}{*}{Method} & \multicolumn{2}{c}{MR-RATE} & \multicolumn{4}{c}{BraTS} \\
\cmidrule(lr){2-3}\cmidrule(l){4-7}
 & Real (\%) & Anat. $\uparrow$ & Real (\%) & Anat. $\uparrow$ & Lesion $\uparrow$ & Mask $\uparrow$ \\
\midrule
Real data
 & 40.00 & 4.00 & 45.00 & 3.25 & 3.75 & 3.75 \\
 \midrule
MLD~\cite{bounoua2024multi}
 & 35.00 & 2.71 & 30.00 & 3.00 & 3.47 & 3.40 \\
AnySyn
 & \textbf{75.00}
 & \textbf{3.63}
 & \textbf{40.00}
 & \textbf{3.13}
 & \textbf{3.81}
 & \textbf{3.63} \\
\bottomrule
\end{tabular*}
\vspace{-1em}
\end{table}

\begin{figure}[!t]
\centering
\includegraphics[width=0.92\columnwidth]
{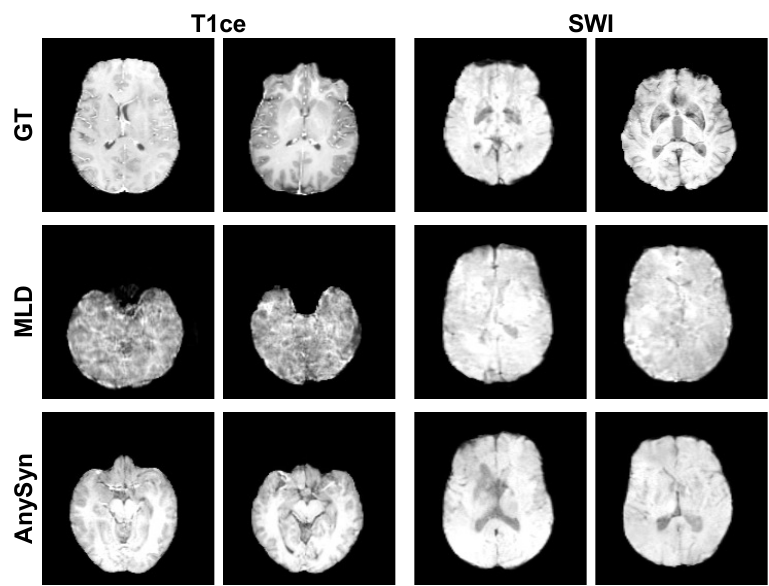}
\caption{Comparison of unconditional T1ce and SWI generation in the user study. These images come from jointly generating all five MRI sequences after cross-dataset training.}
\label{fig:cross-dataset-examples}
\end{figure}

\parag{Qualitative Evaluation.}
To assess generation quality from a clinical perspective, we conduct a user study with a radiologist and a neurologist. They evaluate AnySyn and MLD outputs alongside real data, with method identities hidden. 
The study evaluates realism and cross-modal anatomical consistency of unconditional samples from cross-dataset models. We also assess lesion consistency and mask agreement using separate models trained jointly on four BraTS sequences and tumor masks.
Each evaluates 100 cases, totaling 200. Details are in \suppref{sec:reader-study-protocol}.

\cref{fig:cross-dataset-examples} presents generated T1ce and SWI images alongside real references. AnySyn examples show realistic appearance and plausible anatomy, whereas MLD examples show less distinct anatomical structures. 
The user study in \cref{tab:union-reader-study} supports these observations. Users judge AnySyn outputs as real more often than MLD outputs for both T1ce and SWI, and the pooled difference is significant ($p=0.01$). AnySyn also receives higher ratings than MLD in all four consistency columns, and this advantage also holds when the ratings are pooled ($p=0.01$). In contrast, it does not differ significantly from real data in realism ($p=0.18$) or consistency ($p=0.35$), so users can hardly tell its outputs from real volumes. The $p$-values test whether a gap could arise by chance, using two-sided $t$-tests that account for user differences (\suppref{sec:reader-study-protocol}).

\begin{figure}[!t]
\centering
\includegraphics[width=\columnwidth]{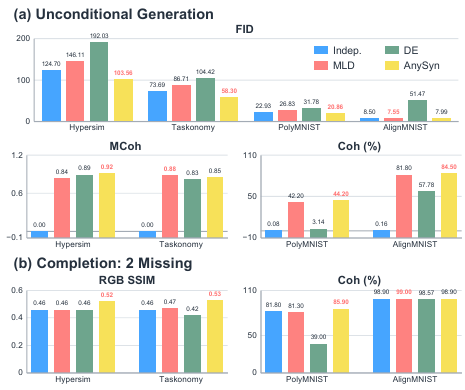}
\caption{Synthesis beyond medical imaging. (a) Unconditional generation. (b) Completion with two missing modalities. 
FID measures distributional similarity to real data; MCoh and Coh assess cross-modal consistency for indoor scenes and digits, respectively. For indoor-scene completion, SSIM evaluates reconstructed RGB images.
The remaining metrics and full results are reported in \suppref{tab:2d-full-main}. Best results are shown in \textcolor{red!55}{\textbf{bold}} red text. 
}
\label{fig:2d-results}
\vspace{-1em}
\end{figure}

\subsection{Synthesis Beyond Medical Imaging}
To explore the potential of AnySyn beyond medical imaging, we evaluate both synthesis tasks on indoor scenes and handwritten digits. \cref{fig:2d-results} summarizes generation quality, cross-modal consistency, and completion performance.

\parag{Unconditional Generation.}
Across the four benchmarks, AnySyn achieves better or comparable performance relative to the baselines. In contrast, independent generators have near-zero coherence, which highlights the benefits of joint modeling. These results show that AnySyn maintains strong generation quality and consistency beyond medical data.

\parag{Completion.}
With two missing modalities, AnySyn achieves the highest RGB SSIM on indoor-scene benchmarks and better or comparable Coh on digit benchmarks. This shows its ability to complete missing modalities from partial observations beyond medical imaging. Full results beyond RGB completion are reported in \suppref{tab:2d-full-main}.

\begin{table}[t]
\centering
\caption{Downstream performance on real test data. Real only, Syn, and Real + Syn use real, synthetic, and combined training data, respectively. BraTS reports whole-tumor Dice; indoor scenes report depth accuracy $\delta_1$ and mean angular error (mAE, degrees) for surface normals. Best generator results, including ties, are \textbf{bold}. Protocol settings are in \suppref{sec:sample-provenance}.}
\label{tab:downstream}
\label{tab:downstream-mri}
\label{tab:downstream-2d}
\fontsize{6}{7}\selectfont
\setlength{\tabcolsep}{0.5pt}
\renewcommand{\arraystretch}{1.12}
\begin{tabular*}{\columnwidth}{@{\extracolsep{\fill}}lcc@{\hspace{2pt}}cccc@{\hspace{2pt}}cccc@{}}
\toprule
 & \multicolumn{2}{c}{BraTS} & \multicolumn{4}{c}{Hypersim} & \multicolumn{4}{c}{Taskonomy} \\
\cmidrule(lr){2-3}\cmidrule(lr){4-7}\cmidrule(l){8-11}
 & Syn & Real + Syn & \multicolumn{2}{c}{Syn} & \multicolumn{2}{c}{Real + Syn} & \multicolumn{2}{c}{Syn} & \multicolumn{2}{c}{Real + Syn} \\
\cmidrule(lr){2-2}\cmidrule(lr){3-3}\cmidrule(lr){4-5}\cmidrule(lr){6-7}\cmidrule(lr){8-9}\cmidrule(l){10-11}
Generator & Dice$\uparrow$ & Dice$\uparrow$ & $\delta_1{\uparrow}$ & mAE$^\circ{\downarrow}$ & $\delta_1{\uparrow}$ & mAE$^\circ{\downarrow}$ & $\delta_1{\uparrow}$ & mAE$^\circ{\downarrow}$ & $\delta_1{\uparrow}$ & mAE$^\circ{\downarrow}$ \\
\midrule
Real only & \multicolumn{2}{c}{Dice: 0.87} & \multicolumn{4}{c}{$\delta_1$: 0.26\quad mAE: 45.57} & \multicolumn{4}{c}{$\delta_1$: 0.47\quad mAE: 25.86} \\
\midrule
Indep.~\cite{zhao2026maisi,rombach2022high} & 0.12 & 0.81 & 0.24 & 50.37 & 0.27 & 44.11 & 0.27 & 49.80 & 0.46 & 25.73 \\
MoPoE~\cite{sutter2021generalized} & 0.00 & 0.82 & 0.22 & 52.39 & 0.27 & 44.11 & 0.27 & 47.15 & 0.47 & 25.45 \\
MMVAE+~\cite{palumbo2023mmvae} & 0.40 & 0.83 & 0.15 & 65.22 & 0.27 & 44.41 & 0.18 & 55.67 & 0.46 & 26.13 \\
MLD~\cite{bounoua2024multi} & 0.73 & 0.83 & 0.28 & 41.24 & 0.29 & 41.16 & \textbf{0.45} & 27.26 & \textbf{0.50} & 23.22 \\
DE~\cite{rojas2025diffuse} & 0.75 & 0.84 & 0.25 & 47.45 & 0.26 & 42.68 & 0.40 & 30.69 & 0.49 & 23.39 \\
AnySyn & \textbf{0.82} & \textbf{0.85} & \textbf{0.33} & \textbf{37.53} & \textbf{0.32} & \textbf{37.90}
& \textbf{0.45} & \textbf{26.40} & \textbf{0.50} & \textbf{22.81} \\
\bottomrule
\end{tabular*}
\vspace{-1em}
\end{table}

Together, these results support the broader applicability of AnySyn, combining competitive synthesis performance with flexibility across tasks and modality configurations.

\begin{figure*}[!t]
\centering
\includegraphics[width=\textwidth]{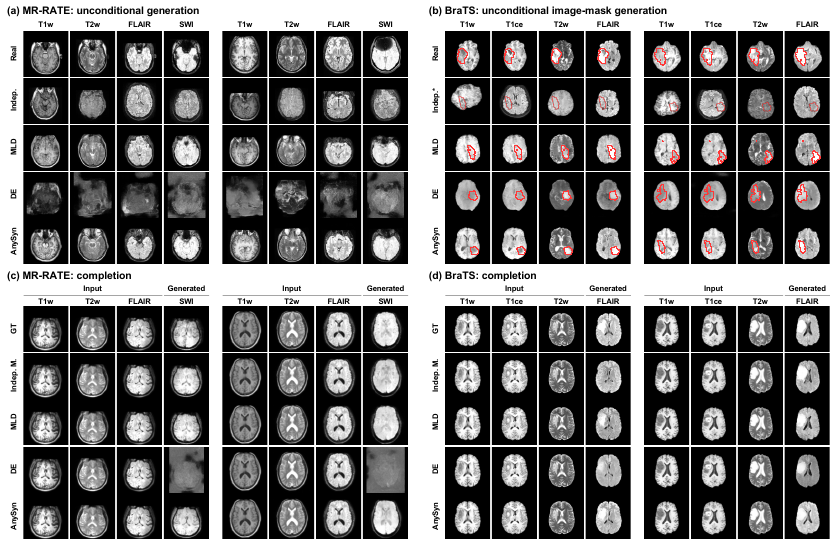}
\caption{MRI generation and completion examples. (a) Unconditional MR-RATE generation. (b) Unconditional BraTS image-mask generation, with \textcolor[RGB]{255,55,55}{\textbf{red}} boundaries showing the paired masks. (c) SWI completion from T1w, T2w, and FLAIR on MR-RATE. (d) FLAIR completion from T1w, T1ce, and T2w on BraTS. Real rows show real multimodal samples; GT denotes paired ground truth for completion.}
\label{fig:mri-qualitative}
\vspace{-0.5em}
\end{figure*}

\subsection{Downstream Tasks}
\label{sec:mri-downstream}
To assess the practical utility of the generated data, we use them to train predictors for tumor segmentation and scene prediction. \cref{tab:downstream} compares real-only, synthetic-only, and combined training under matched predictor settings, with evaluation on real test data.

For BraTS, AnySyn jointly generates four MRI sequences and a whole-tumor mask. 
Synthetic-only training approaches the real-only reference, indicating that the generated pairs provide useful supervision for tumor segmentation. It also outperforms training on other generators' outputs. 
Combining data further narrows the gap to the real-only reference. 
The remaining gap may reflect distribution differences between synthetic and real data. 
The higher lesion-consistency and mask-agreement ratings in the user study (\cref{tab:union-reader-study}) complement these segmentation results.

For depth and surface-normal prediction on Hypersim and Taskonomy, AnySyn provides the best results among generators under synthetic-only and combined training. In synthetic-only training, it even exceeds the real-only reference on Hypersim. And adding AnySyn samples to real data improves performance on both tasks over training on real data alone. These results support the utility of AnySyn samples for downstream training and data augmentation.

\subsection{Qualitative Analysis}
\cref{fig:mri-qualitative} compares AnySyn with independent baselines, MLD, and DE on MRI generation and completion. In unconditional generation (a, b), AnySyn produces clear anatomical structures that correspond across sequences. Independent generation yields different anatomy across modalities, while MLD shows less distinct tissue detail and DE produces blurred or noisy images. On BraTS, AnySyn also generates whole-tumor masks that align with the visible lesion regions across sequences.

For completion (c, d), each method receives the same three observed sequences. AnySyn reconstructs SWI on MR-RATE and FLAIR on BraTS with ventricular shapes and tissue boundaries that closely follow the paired ground truth. Indep. M. and MLD recover the main anatomy, but some local structures are less distinct. DE retains visible noise in MR-RATE completion and produces smoother BraTS outputs. These examples illustrate the ability of AnySyn to preserve anatomical structure while generating the target sequence's contrast.
Additional MRI and 2D synthesis examples are provided in \suppref{fig:additional-synthesis}.

\section{Conclusion}
\label{sec:conclusion}
We have proposed AnySyn, which makes a pretrained unimodal generator an any-to-any multimodal one and trains it from partially observed samples. 
One model thereby serves both generation and completion. 
It learned five brain MRI sequences from two datasets that never observe them together, and synthesized for each dataset the sequences it lacks. 
In generation, its samples are of higher quality than those of the baselines, clinicians rate them as more realistic, and they train tumor segmentation better.
In completion, it is comparable to a model trained only for that task. 
Multimodal generative models can thus learn from the union of what datasets observe rather than from their intersection.

\parag{Limitations and Future Work.}
Our MRI experiments cover only five brain sequences, and all modalities must be images of the same size, since they pass through one backbone.
Future work will add more imaging modalities, such as further MRI sequences, CT, and PET, then move beyond images to the radiology report as a text modality, and finally extend to larger multimodal tasks beyond medical imaging.

\subsubsection*{Acknowledgments}
This work was supported by the Research Council of Finland through Academy Project 376209, ELLIS Institute Finland, and the School of Electrical Engineering, Aalto University.
It was supported in part by Business Finland through the Rise to Challenge programme (FINe-Health Foundry).
We acknowledge CSC – IT Center for Science, Finland, for providing access to Roihu and LUMI, owned by the EuroHPC Joint Undertaking and hosted by CSC Finland in collaboration with the LUMI consortium.

\section*{LLM Usage Statement}
LLM-based assistants (ChatGPT and Codex, OpenAI; Claude Code, Anthropic) were used by the authors as tools, in an assisting role only.
They were used to help edit the text of the paper and the supplementary material, to correct grammar and refine language, to edit figure layouts, and to write and check scripts for data processing and result aggregation.
All text they edited was rewritten or revised by the authors, and no generated text was used without review.
The authors directed each change, checked every number against the experiment outputs, and verified every reference against its source.
The research questions, method, experiments, and conclusions are the authors' own, and the proposed method and evaluation protocol do not involve LLMs.
The authors take full responsibility for the content.

{
    \small
    \bibliographystyle{ieeenat_fullname}
    \bibliography{hintbib/string, hintbib/reference, hintbib/supplement}
}

\def\supplementonly{1}
\def\AnySynBibFiles{}
\newcommand{\AnySynBibliography}[1]{}
\ifdefined\paperonly\expandafter \fi
\ifdefined\AnySynDropFrontMatter\egroup\fi
\ifdefined\supplementonly\newcommand{\suppcite}[1]{\cite{#1}}\else\newcommand{\suppcite}[1]{\unskip}\fi

\clearpage
\setcounter{page}{1}
\renewcommand{\thepage}{S\arabic{page}}
\maketitlesupplementary
\appendix
\setcounter{equation}{0}
\renewcommand{\theequation}{S\arabic{equation}}
\renewcommand{\theHequation}{supp.\arabic{equation}}
\setcounter{figure}{0}
\renewcommand{\thefigure}{S\arabic{figure}}
\renewcommand{\theHfigure}{supp.\arabic{figure}}
\setcounter{table}{0}
\renewcommand{\thetable}{S\arabic{table}}
\renewcommand{\theHtable}{supp.\arabic{table}}
\startcontents[supp]
\noindent\textbf{Contents}\par\smallskip
\begingroup
\renewcommand{\numberline}[1]{#1\hskip 1em}
\printcontents[supp]{}{1}{\setcounter{tocdepth}{2}}
\endgroup
\bigskip
\section*{Ethics Statement}
\addcontentsline{toc}{section}{Ethics Statement}
This work follows the CVPR ethics guidelines and involved no interaction with patients or intervention on them, and we collected no patient data. All MRI data used (MR-RATE~\cite{forithmus2026mrrate} and BraTS~\cite{menze2014multimodal,bakas2017advancing,baid2021rsna}) come from public datasets released by other researchers.
The two users of the user study in \cref{sec:reader-study-protocol} are clinicians and co-authors of this paper. The study therefore involved no participants other than the authors, and no ethics review was carried out. They did not take part in developing the method or in generating the cases, and they first saw the cases in the study.

\section{Modality Attention and Training through Projections}
\label{sec:locality}
\paragraph{Modality Attention Layer.}
Before attention, the local tokens at each spatial position are layer-normalized and receive modality embeddings. Each global token is the average of one modality's input tokens over all spatial positions, followed by layer normalization, a learned linear projection, and embeddings that identify its modality and mark it as a global token. The local tokens supply the queries, while the local and global tokens supply the keys and values. Each layer uses multi-head attention, and its output projection weights and bias are initialized to zero. In our U-Net implementations, the layers follow the downsampling blocks, middle block, and upsampling blocks.

\parag{Masked Attention.}
At a fixed spatial position, consider one attention head with projected queries $\bQ$, keys $\bK$, values $\bV$, and head width $\headwidth$. The subscripts $\mathrm{obs}$ and $\mathrm{unobs}$ select tokens from $\bM\setminus\bbM$ and $\bbM$, respectively. Key and value selections include both local and global tokens. The attention weights satisfy
\begin{equation}
\begin{gathered}
\bA=\softmax\!\left(\frac{\bQ\bK^\top}{\sqrt{\headwidth}}+\bB\right),\\
\bA_{:,\mathrm{unobs}}=0,\\
\bA_{\mathrm{obs},\mathrm{obs}}
=\softmax\!\left(\frac{\bQ_{\mathrm{obs}}\bK_{\mathrm{obs}}^\top}{\sqrt{\headwidth}}\right).
\end{gathered}
\label{eq:masked-attention}
\end{equation}
Equation~\ref{eq:masked-attention} follows because the logits of unobserved keys are $-\infty$, so their exponentials vanish from the softmax numerator and denominator. Each sample has at least one observed modality. The output for observed queries is therefore $\bA_{\mathrm{obs},\mathrm{obs}}\bV_{\mathrm{obs}}$, exactly the attention over observed tokens alone. This equality holds for every head and is preserved by their concatenation and output projection.

\parag{Invariance to Unobserved Inputs.}
Fix the observed modalities, time, model parameters, and any stochastic-layer draws. Assume that backbone operations, including normalization, act independently on each modality branch; that global tokens use only their own branch; and that each modality attention layer masks every unobserved local and global key. Under these conditions, changing the inputs of the unobserved modalities leaves the output velocities of the observed branches unchanged. Specifically, inputs $\bz_\flowtime$ and $\bz'_\flowtime$ that agree on the observed branches satisfy
\begin{equation}
\bv^\imod_{\backboneparams,\adapterparams}(\bz_\flowtime,\flowtime;\bB)
=\bv^\imod_{\backboneparams,\adapterparams}(\bz'_\flowtime,\flowtime;\bB)
\label{eq:placeholder-invariance}
\end{equation}
for every $\bm^\imod\notin\bbM$.

The argument follows the layers. Equal observed inputs yield equal observed features under branchwise operations. At a modality attention layer, the observed queries, keys, values, and global tokens are equal. Unobserved keys receive zero attention weight. The observed outputs are therefore equal, and the argument continues to the final layer. An unobserved query may read observed features because its outputs remain excluded as keys at later layers. The observed velocity targets also depend only on observed representations and their noise. Both predictions and targets therefore exclude unobserved data.

\parag{Loss and Gradients.}
For fixed noise, time, and stochastic-layer draws, $\sampleloss_\bB$ is the single-sample L1 loss in \mainref{eq:loss}. For every $\bm^\imod\in\bbM$, it satisfies
\begin{equation}
\frac{\partial\sampleloss_\bB}{\partial\bv^\imod_{\backboneparams,\adapterparams}}=0,
\qquad
\frac{\partial\sampleloss_\bB}{\partial\bz_\flowtime^\imod}=0.
\label{eq:missing-gradients}
\end{equation}
Its sum omits unobserved outputs, giving the first equality. The layerwise invariance above makes every observed output independent of unobserved inputs. Applying the chain rule gives the second equality. These statements concern the data-loss gradient through unobserved branches; shared backbone and modality attention parameters still receive gradients through observed branches.

\parag{Expected Training Loss.}
Fix a nonempty set of observed modalities and its mask $\bB$. Under the fixed training draws above, Eq.~\ref{eq:placeholder-invariance} makes $\sampleloss_\bB(\bM\setminus\bbM)$ a function of the observed data alone. Integrating over a complete sample gives
\begin{equation}
\begin{aligned}
&\int\datadist(\bM)\sampleloss_\bB(\bM\setminus\bbM)\,\mathrm{d}\bM\\
&=\int\!\left[\int\datadist(\bM)\,\mathrm{d}\bbM\right]
\sampleloss_\bB(\bM\setminus\bbM)\,\mathrm{d}(\bM\setminus\bbM)\\
&=\int\datadist(\bM\setminus\bbM)\sampleloss_\bB(\bM\setminus\bbM)\,
\mathrm{d}(\bM\setminus\bbM).
\end{aligned}
\label{eq:observed-risk}
\end{equation}
The last equality follows by marginalizing $\datadist(\bM)$ over $\bbM$. Equation~\ref{eq:observed-risk} compares the same masked loss under complete and marginal data sampling. Its parameter gradients are also functions of observed data alone. When these gradients are integrable, the same marginalization gives
\begin{equation}
\begin{aligned}
&\mathbb{E}_{\datadist(\bM)}\!\left[
\nabla_{\backboneparams,\adapterparams}\sampleloss_\bB(\bM\setminus\bbM)\right]\\
&\quad=\mathbb{E}_{\datadist(\bM\setminus\bbM)}\!\left[
\nabla_{\backboneparams,\adapterparams}\sampleloss_\bB(\bM\setminus\bbM)\right].
\end{aligned}
\label{eq:observed-gradient}
\end{equation}
Averaging over noise, time, and stochastic-layer draws preserves Eqs.~\ref{eq:observed-risk} and~\ref{eq:observed-gradient}. For a minibatch indexed by $\ibatch$, the training objective is
\begin{equation}
\flowloss=\mathbb{E}\!\left[
\frac{\sum_\ibatch\nrep_\ibatch\,\sampleloss_{\bB_\ibatch}}{\sum_\ibatch\nrep_\ibatch}
\right],
\label{eq:minibatch-loss}
\end{equation}
where $\nrep_\ibatch$ and $\sampleloss_{\bB_\ibatch}$ are the observed-element count and the loss of sample $\ibatch$, and the expectation is over minibatches, noise, and times. For fixed observation patterns in a minibatch, Eq.~\ref{eq:minibatch-loss} weights each sample loss by its observed-element count. Applying these identities to each sample therefore preserves the implemented minibatch normalization. All observed modalities follow the noise-to-data path in \mainref{eq:path}, with no clean modality supplied as a condition. For complete samples, the masks disappear and the objective reduces to joint training.

\parag{Assumptions and Scope.}
Interpreting actual partially observed data through Eq.~\ref{eq:observed-risk} requires their distribution to match the corresponding marginal of $\datadist(\bM)$. This holds, for example, when the set of observed modalities is independent of sample values within a common population. If this set depends on sample values or source populations differ, training instead follows the observed distributions of those sources and observation patterns.

Observed subsets constrain only the relationships they contain. For example, samples of $(\bm^1,\bm^2)$ and $(\bm^1,\bm^3)$ need not determine the conditional relationship between $\bm^2$ and $\bm^3$. The cross-dataset experiment evaluates the learned transfer empirically on paired targets.

The analysis also treats each modality as either observed or unobserved. Acquisitions that are degraded within one modality, such as undersampled k-space data in accelerated MRI~\suppcite{du2021adaptive} or noisy functional MRI volumes~\suppcite{zhao2020conv3dlstm}, are outside its scope.

\section{MRI Preprocessing}
\label{sec:mri-preprocessing}
\paragraph{MR-RATE.}
We use the coregistered MR-RATE volumes and resample the observed modalities in each study onto a shared axial reference grid. We select the reference from available axial acquisitions in the order T2w, FLAIR, T1w, and SWI. Studies without an axial reference are excluded. We also exclude studies whose reference grid has voxel spacing above $2$ mm along any axis; this filter is applied before resizing. We retain complete studies and partially observed studies with two or three observed modalities.

To standardize the inputs, we reorient the volumes to right-anterior-superior (RAS) orientation and resize them to $128\times192\times192$ voxels using trilinear interpolation. We normalize each modality independently by clipping intensities at the first and ninety-ninth percentiles and linearly scaling them to $[-1,1]$. Complete and partially observed samples undergo the same preprocessing for their observed modalities.

We preserve the official patient-level partition for all retained studies. After filtering, the complete-sample counts are $37{,}302$ for training, $1{,}496$ for validation, and $2{,}320$ for testing. Training also uses $6{,}327$ partially observed samples. These counts refer to studies rather than unique patients.

MR-RATE also pairs each study with a radiology report. We use only the images. Reports are the input and output of assistive report-writing systems~\suppcite{wang2024copilotcad}, and adding them as a text modality is left to future work.

\parag{BraTS.}
BraTS 2021 provides coregistered, skull-stripped volumes on a $240\times240\times155$ grid with $1$ mm isotropic voxel spacing. We retain all $1{,}251$ annotated cases from the official training set and all four MRI modalities. We reorient the images and masks to RAS, clip negative image intensities to zero, and resize the whole field of view to $128\times192\times192$ voxels. Images use trilinear interpolation, whereas masks use nearest-neighbor interpolation. Image intensities follow the same per-modality normalization as MR-RATE.

For joint image-mask generation and downstream segmentation, we combine the annotated tumor regions into a binary whole-tumor mask. We use a patient-level split of $951$ training, $60$ validation, and $240$ test cases. The split groups cases from the same patient and is stratified by source collection.

\section{2D Dataset Settings}
\label{sec:2d-data-settings}
\paragraph{Indoor Scenes.}
We retain Hypersim's official scene-level split, selecting $120$, $8$, and $20$ scenes for training, validation, and testing, respectively. Our Taskonomy subset follows the building-level tiny split and contains $24$, $5$, and $5$ buildings, respectively. We sample Taskonomy frames in proportion to each building's size, using random seed $0$ to match the Hypersim sample counts. Each dataset contains $19{,}165$ training, $1{,}055$ validation, and $3{,}029$ test samples. Each sample groups four modalities from one frame, represented at $192\times256$ pixels.

\parag{Handwritten Digits.}
PolyMNIST uses its provided training and test splits, while AlignMNIST follows the original MNIST split. Each contains $60{,}000$ training and $10{,}000$ test samples. We zero-pad PolyMNIST images from $28\times28$ to $32\times32$ pixels. AlignMNIST renders each digit at $64\times64$ pixels in four fixed colors. Each view uses random crops from one fixed CIFAR-10 training image; the four background images have indices $7$, $1234$, $2500$, and $4096$.

\parag{Partially Observed Training Samples.}
For the indoor datasets, frames from the second half of the sorted training scenes or buildings are made partially observed. Each retains three modalities with probability $0.60$ or two with probability $0.40$. For each digit dataset, the first $30{,}000$ training samples remain complete and the remaining $30{,}000$ are made partially observed. PolyMNIST retains four, three, or two modalities with probabilities $0.50$, $0.30$, and $0.20$; AlignMNIST retains three or two with probabilities $0.60$ and $0.40$. Given the number retained, the modality subset is sampled uniformly. The observed subsets are fixed using random seed $0$, and unobserved modalities are excluded from training. Validation and test samples remain complete.

\section{Training and Inference Details}
\label{sec:table-protocol-notes}
Training follows the main paper. The implementation indexes time by $1-\flowtime$, so it runs from data to noise. The representation $\bz_\flowtime$ and the velocity target $\bz^\imod-\beps^\imod$ are the same as in the main paper, so the L1 objective is unchanged.

The MRI initialization is the released MAISI-v2 model for brain MRI~\cite{nvidia2026nvgenerate}. Training from scratch keeps the frozen pretrained encoder for latent-space generation. For completion, Indep. M. uses the same models as Indep. with masked conditional training.

\parag{Adaptations of Published Baselines.}
MLD keeps the mixture of joint and masked conditional training of the original method, with masked conditional training in $20.00\%$ of batches. It replaces the modality-specific autoencoders and the residual multilayer perceptron with our benchmark representations and a channel-stacked U-Net, replaces diffusion with flow matching, and encodes observations using binary observation planes. We widen the U-Net to match the forward floating-point operations (FLOPs) of AnySyn. Within each benchmark, MLD trains on complete samples. For cross-dataset training, we fill unobserved inputs with noise, set their observation planes to zero, and compute losses only for observed targets.

Diffuse Everything (DE) extends the continuous stream of its published image-text model to all benchmark modalities with image or volumetric patch embeddings. It keeps independent modality times, the multimodal Transformer blocks, and Heun sampling, with its width chosen to match our forward FLOPs. For partially observed samples, it receives noise at the terminal time for unobserved modalities, omits their losses, and masks their attention keys. We also add warmup for the exponential moving average and scale the learning-rate warmup to the training budget.

MoPoE and MMVAE+ use the objectives of the MLD repository, with convolutional encoders and decoders adapted to each benchmark. For partially observed samples, both aggregate only the observed experts and reconstruct only observed targets. \mainref{tab:capabilities} describes the original methods.

For DE, we compare the linear and $\rho=7$ Heun grids and select one per benchmark by unconditional FID, which gives $\rho=7$ for all 2D benchmarks and linear for MRI. The choice also applies to completion and downstream evaluation, and \cref{tab:de-rho-unconditional,tab:de-rho-completion,tab:de-grid-transfer} report both grids. We report the best of three DE training runs. Neither the warmup adjustments nor the choice of grid removed the poor generation performance and low cross-modal consistency on MR-RATE.

\parag{Sampling.}
AnySyn, Indep., and MLD integrate the velocity field with $30$ Euler steps. DE uses $50$ Heun steps, which amount to $99$ network evaluations, and CoPeDiT uses $200$ DDIM steps. MoPoE and MMVAE+ decode their latent variables in one pass.

In completion, AnySyn re-noises the observed representations at every step with \mainref{eq:path}, using noise that is fixed across steps. Each step is evaluated twice. After the first evaluation, the unobserved representations are resampled at the same time $\flowtime$, as in RePaint~\cite{lugmayr2022repaint}. With the clean estimate $\hat{\bz}^\imod=\bz_\flowtime^\imod+(1-\flowtime)\bv^\imod_{\backboneparams,\adapterparams}$, each unobserved $\bz_\flowtime^\imod$ is replaced by $(1-\flowtime)\beps^\imod+\flowtime\hat{\bz}^\imod$ with newly drawn noise $\beps^\imod$. The second evaluation takes the Euler step. Both evaluations use reconstruction guidance. It takes the gradient of the mean squared error between $\hat{\bz}^\imod$ and $\bz^\imod$ over the observed modalities with respect to the unobserved inputs, divides it by its root mean square, and subtracts it from the unobserved velocities with weight $0.20$. MLD uses the same resampling and guidance. The other baselines take the observed modalities as clean inputs, as in their papers. The evaluated MMVAE+ sampler selects one observed modality, which explains its similar MRI reconstruction scores across the numbers of missing modalities.

\parag{Cross-Dataset Evaluation.}
\label{sec:cross-dataset-protocol}
Training shares only T1w: MR-RATE supplies T1w/T2w/SWI and BraTS T1w/FLAIR/T1ce. The paired evaluation in \mainref{tab:incomplete-training} conditions on the three sequences that each source observes and uses $240$ test samples per source. MCoh compares each generated target with the observed T1w, with source-specific real calibration.

\begin{figure*}[t]
\centering
\includegraphics[width=\textwidth]{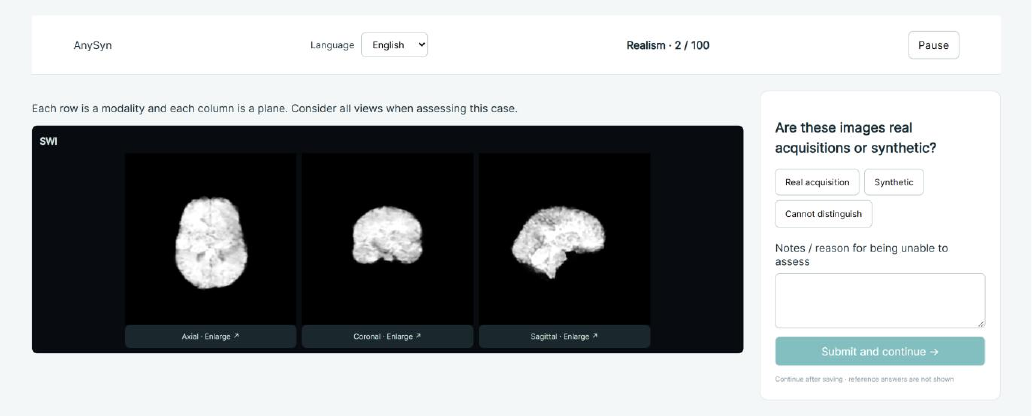}
\caption{User-study interface for source judgments, shown with an example SWI case. Users inspect axial, coronal, and sagittal views, enlarge individual images, and select real acquisition, synthetic, or cannot distinguish.}
\label{fig:user-study-interface}
\vspace{0.6em}
\begin{minipage}[t]{0.485\textwidth}
\centering
\includegraphics[width=\linewidth]{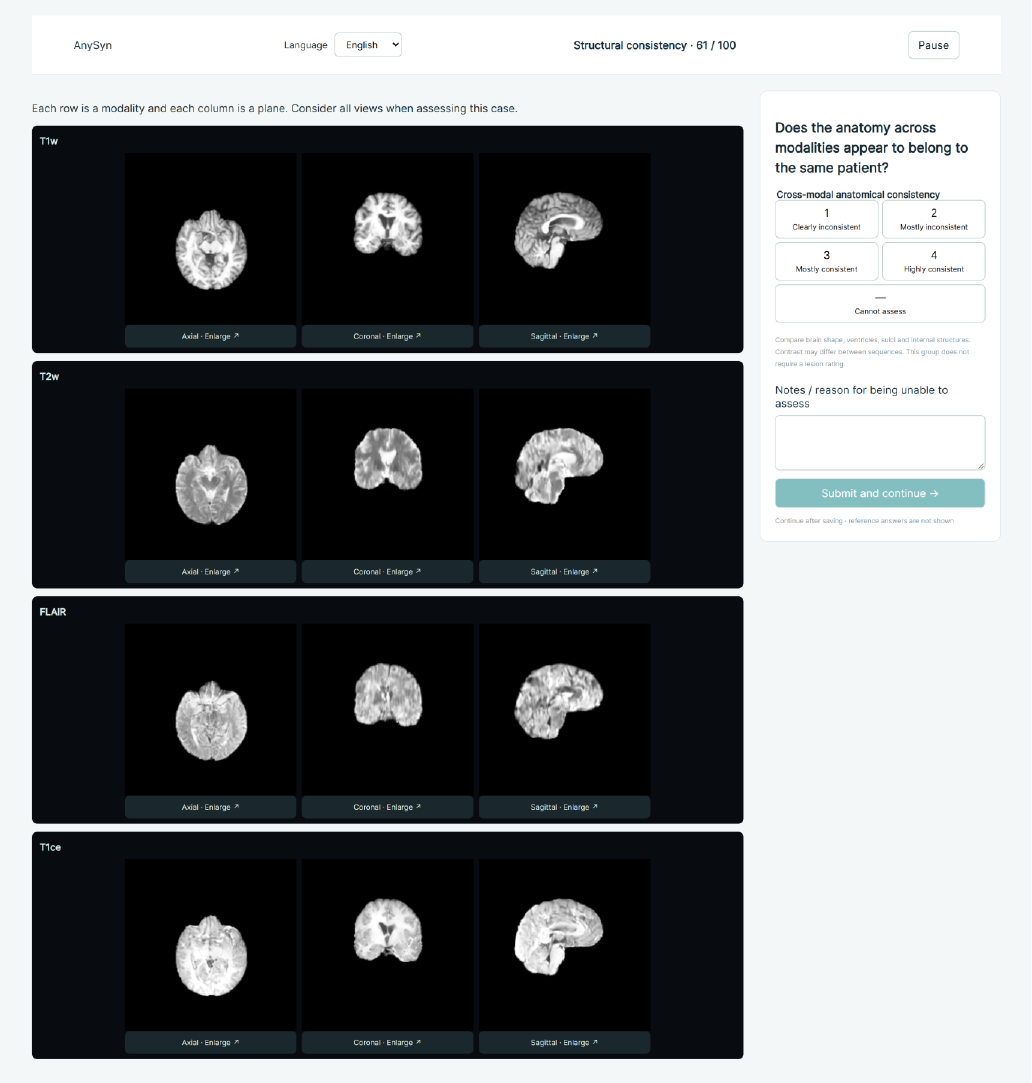}
\caption{User-study interface for cross-modal anatomical consistency, shown with an example MRI case. Rows contain different sequences, and columns show axial, coronal, and sagittal views. Users assign a score from 1 to 4 or select cannot assess.}
\label{fig:user-study-anatomy-interface}
\end{minipage}\hfill
\begin{minipage}[t]{0.485\textwidth}
\centering
\includegraphics[width=\linewidth]{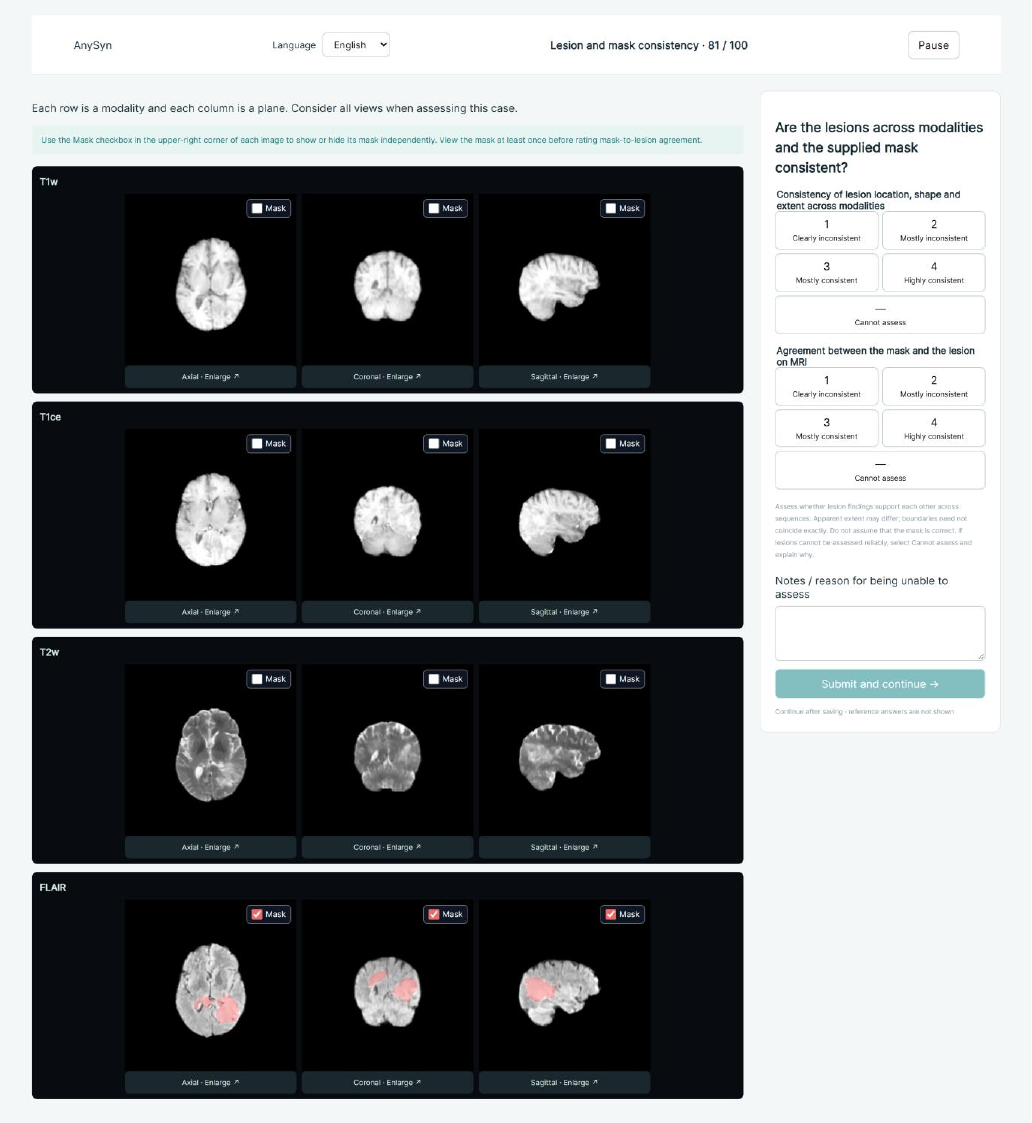}
\caption{User-study interface for lesion consistency and mask agreement, shown with an example BraTS case. Users rate lesion consistency across sequences and agreement between the mask and the visible lesion on a scale from 1 to 4.}
\label{fig:user-study-lesion-interface}
\end{minipage}
\end{figure*}

\parag{User Study.}
\label{sec:reader-study-protocol}
The two users are clinical experts with many years of experience, a radiologist and a neurologist. The three task interfaces are shown in \cref{fig:user-study-interface,fig:user-study-anatomy-interface,fig:user-study-lesion-interface}. Each provides three orthogonal views and per-image enlargement controls.

\cref{tab:reader-source-full,tab:reader-consistency-full} report complete results for R01 (radiologist), R02 (neurologist), and both users pooled. Both users completed 100 cases each: 60 source judgments, 20 cross-modal anatomy ratings, and 20 image-mask ratings. Methods and source labels were hidden from users.

The source-judgment task presents unconditional T1ce and SWI generations from the cross-dataset models alongside real volumes. Generated T1ce uses the MR-RATE acquisition-spacing configuration, with real T1ce references from BraTS; generated SWI uses the BraTS acquisition-spacing configuration, with real SWI references from MR-RATE. Users select real, synthetic, or uncertain, and the percentages use all judgments of a method and sequence as their denominator.

The consistency tasks show the MRI sequences together in axial, coronal, and sagittal views. Users rate cross-modal anatomical consistency for the cross-dataset samples. For joint BraTS image-mask samples, they rate lesion consistency across sequences and agreement between the mask and the visible lesion. Ratings range from 1 to 4, and unavailable ratings are excluded from each mean.

\parag{Statistical Analysis.}
The $p$-values in the main paper pool the responses into the two questions of the study. Realism pools the T1ce and SWI source judgments and counts a judgment as $1$ if the user selects real and as $0$ otherwise. Consistency pools the anatomy, lesion, and mask ratings with one score per case, where the lesion and mask ratings of a case are averaged. For each pair of methods, we fit a linear model with the method, the user, and the sequence or rating type as factors, and we report the two-sided $t$-test of the method effect.

AnySyn is judged real in $57.50\%$ of its $40$ source judgments, MLD in $32.50\%$, and real data in $42.50\%$. The mean consistency scores are $3.55$ for AnySyn ($32$ cases), $3.16$ for MLD ($28$ cases), and $3.69$ for real data ($16$ cases). AnySyn differs from MLD in realism ($p=0.01$) and in consistency ($p=0.01$). It does not differ significantly from real data in realism ($p=0.18$) or in consistency ($p=0.35$).

\begin{table*}[t]
\centering
\caption{Source judgments of the MRI user study by user and pooled. $N$ is the number of judgments per method and sequence.}
\label{tab:reader-source-full}
\footnotesize
\setlength{\tabcolsep}{3pt}
\renewcommand{\arraystretch}{1.12}
\begin{tabular*}{\textwidth}{@{\extracolsep{\fill}}lccccccc@{}}
\toprule
 & & \multicolumn{3}{c}{T1ce (\%)} & \multicolumn{3}{c}{SWI (\%)} \\
\cmidrule(lr){3-5}\cmidrule(l){6-8}
Method & $N$ & Judged real & Synthetic & Uncertain & Judged real & Synthetic & Uncertain \\
\midrule
\multicolumn{8}{l}{\textbf{R01 (radiologist)}} \\
Real data & 10 & 50.00 & 20.00 & 30.00 & 40.00 & 30.00 & 30.00 \\
MLD~\cite{bounoua2024multi} & 10 & 0.00 & 100.00 & 0.00 & 0.00 & 100.00 & 0.00 \\
AnySyn & 10 & 60.00 & 30.00 & 10.00 & 10.00 & 60.00 & 30.00 \\
\midrule
\multicolumn{8}{l}{\textbf{R02 (neurologist)}} \\
Real data & 10 & 30.00 & 70.00 & 0.00 & 50.00 & 50.00 & 0.00 \\
MLD~\cite{bounoua2024multi} & 10 & 70.00 & 30.00 & 0.00 & 60.00 & 40.00 & 0.00 \\
AnySyn & 10 & 90.00 & 10.00 & 0.00 & 70.00 & 30.00 & 0.00 \\
\midrule
\multicolumn{8}{l}{\textbf{Pooled users}} \\
Real data & 20 & 40.00 & 45.00 & 15.00 & 45.00 & 40.00 & 15.00 \\
MLD~\cite{bounoua2024multi} & 20 & 35.00 & 65.00 & 0.00 & 30.00 & 70.00 & 0.00 \\
AnySyn & 20 & 75.00 & 20.00 & 5.00 & 40.00 & 45.00 & 15.00 \\
\bottomrule
\end{tabular*}
\end{table*}

\begin{table*}[t]
\centering
\caption{Consistency ratings of the MRI user study by user and pooled. The scores range from 1 to 4. Counts give valid / total ratings.}
\label{tab:reader-consistency-full}
\footnotesize
\setlength{\tabcolsep}{3pt}
\renewcommand{\arraystretch}{1.12}
\begin{tabular*}{\textwidth}{@{\extracolsep{\fill}}lcccccccc@{}}
\toprule
 & \multicolumn{2}{c}{MR-RATE anatomy}
 & \multicolumn{2}{c}{BraTS anatomy}
 & \multicolumn{2}{c}{BraTS lesion consistency}
 & \multicolumn{2}{c}{BraTS mask agreement} \\
\cmidrule(lr){2-3}\cmidrule(lr){4-5}\cmidrule(lr){6-7}\cmidrule(l){8-9}
Method & Mean $\uparrow$ & Count & Mean $\uparrow$ & Count & Mean $\uparrow$ & Count & Mean $\uparrow$ & Count \\
\midrule
\multicolumn{9}{l}{\textbf{R01 (radiologist)}} \\
Real data & 4.00 & 2 / 2 & 3.00 & 2 / 2 & 3.75 & 4 / 4 & 3.50 & 4 / 4 \\
MLD~\cite{bounoua2024multi} & 2.00 & 3 / 4 & 2.00 & 2 / 4 & 3.25 & 8 / 8 & 3.25 & 8 / 8 \\
AnySyn & 3.50 & 4 / 4 & 2.75 & 4 / 4 & 3.88 & 8 / 8 & 3.50 & 8 / 8 \\
\midrule
\multicolumn{9}{l}{\textbf{R02 (neurologist)}} \\
Real data & 4.00 & 2 / 2 & 3.50 & 2 / 2 & 3.75 & 4 / 4 & 4.00 & 4 / 4 \\
MLD~\cite{bounoua2024multi} & 3.25 & 4 / 4 & 3.50 & 4 / 4 & 3.71 & 7 / 8 & 3.57 & 7 / 8 \\
AnySyn & 3.75 & 4 / 4 & 3.50 & 4 / 4 & 3.75 & 8 / 8 & 3.75 & 8 / 8 \\
\midrule
\multicolumn{9}{l}{\textbf{Pooled users}} \\
Real data & 4.00 & 4 / 4 & 3.25 & 4 / 4 & 3.75 & 8 / 8 & 3.75 & 8 / 8 \\
MLD~\cite{bounoua2024multi} & 2.71 & 7 / 8 & 3.00 & 6 / 8 & 3.47 & 15 / 16 & 3.40 & 15 / 16 \\
AnySyn & 3.63 & 8 / 8 & 3.13 & 8 / 8 & 3.81 & 16 / 16 & 3.63 & 16 / 16 \\
\bottomrule
\end{tabular*}
\end{table*}

\begin{figure}[!t]
\centering
\includegraphics[width=\columnwidth]{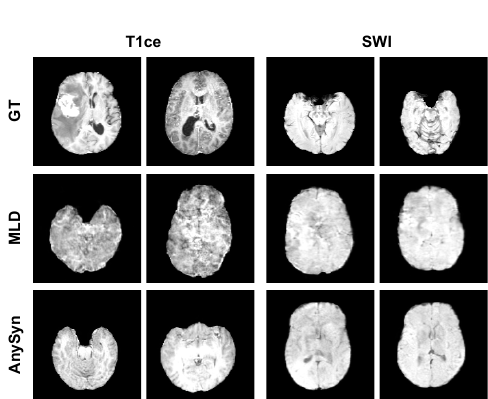}
\caption{Additional T1ce and SWI examples judged real in the user study. These images come from jointly generating all five MRI sequences after cross-dataset training. Real T1ce and SWI references come from BraTS and MR-RATE, respectively.}
\label{fig:user-study-realism}
\end{figure}

\begin{figure*}[!t]
\centering
\includegraphics[width=\textwidth]{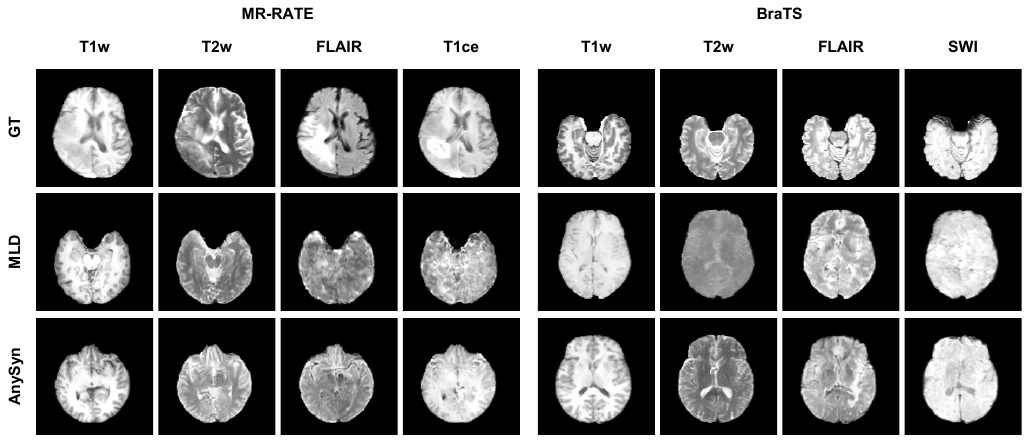}
\caption{Cross-modal anatomy examples receiving the highest consistency score. Each group shows four sequences from one case per row. MR-RATE and BraTS denote the generation configurations, and their real references come from BraTS and MR-RATE, respectively.}
\label{fig:user-study-anatomy}
\end{figure*}

\begin{figure*}[!t]
\centering
\includegraphics[width=\textwidth]{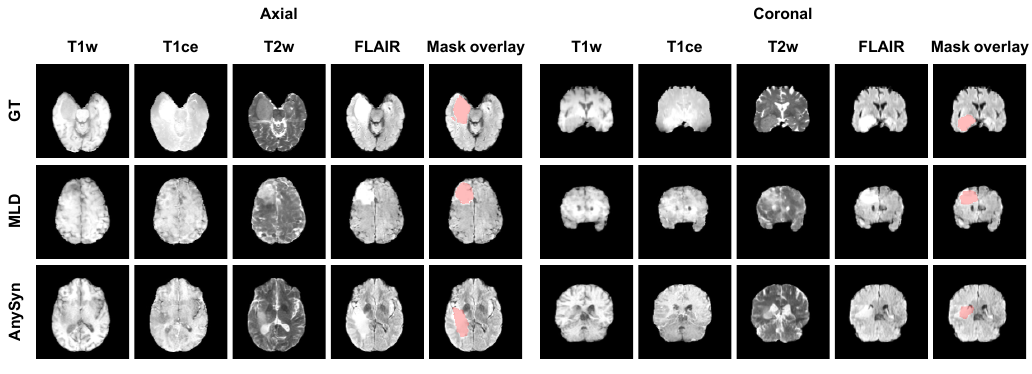}
\caption{BraTS image-mask examples receiving the highest scores for both lesion consistency and mask agreement. Axial and coronal views show the same case within each row. Masks are overlaid on the corresponding FLAIR images.}
\label{fig:user-study-lesion}
\end{figure*}

\parag{Selected Visualizations.}
\cref{fig:user-study-realism,fig:user-study-anatomy,fig:user-study-lesion} show additional user-study examples. GT denotes unpaired real references; modalities within each case remain paired.

\section{Evaluation Metrics and Aggregation}
\label{sec:consistency}
For $r$ missing modalities, we evaluate all missing subsets $\bbM$ with $|\bbM|=r$. Each target has $\binom{\nmod-1}{r-1}$ eligible missing subsets. MRI SSIM and PSNR average missing targets within a subset and then average subsets. Scene metrics average the eligible subsets for their own target. Albedo and reshading participate in the full subset enumeration.

Depth accuracy $\delta_1$ is the fraction of valid pixels satisfying $\max(\hat d/d,d/\hat d)<1.25$, without fitting scale or shift to the ground truth. Unconditional digit Coh is the percentage of samples on which all frozen modality classifiers agree. Completion Coh is the percentage of generated targets classified as the true digit.

\parag{Matching Coherence (MCoh).}
Frozen pair-matching encoders map modalities to corresponding embedding spaces. For a pair of modalities $\imod$ and $\imod'$ with embeddings $\be^{\imod}$ and $\be^{\imod'}$, we compute the centered correlation $\rho^{\imod\imod'}=\operatorname{tr}\operatorname{Cov}(\be^{\imod},\be^{\imod'})/\sqrt{\operatorname{tr}\operatorname{Cov}(\be^{\imod},\be^{\imod})\operatorname{tr}\operatorname{Cov}(\be^{\imod'},\be^{\imod'})}$. We divide each pair's value by its mean real-reference correlation and then average pairs, batches, and three matcher seeds. MCoh is a ratio, rather than a percentage, and can be negative or greater than $1.00$.

Main unconditional MCoh uses $512$ generated samples, in batches of $128$ except BraTS ($64$). Reference pools contain $1{,}280$ samples per 2D benchmark, $1{,}024$ complete MR-RATE test samples, and $192$ BraTS cases. MRI DE MCoh uses $128$ samples. Completion uses observed-generated pairs and averages subsets, with $512$ cases per subset except BraTS ($192$). For cross-dataset completion, the FLAIR-T1w matcher is trained on BraTS and the T2w-T1w matcher on MR-RATE, and the withheld FLAIR and T2w use paired ground truth.

\section{Unconditional Evaluation}
\label{sec:metric-sensitivity}
\paragraph{Evaluation Sets.}
Within each benchmark, all methods use the same test reference set, candidate count, feature extractors, and preprocessing. MR-RATE uses $128$ reference and $128$ candidate volumes; BraTS uses $128$ and $112$, respectively. Each reference and candidate set contains $1{,}500$ samples for Hypersim, $1{,}496$ for Taskonomy, and $5{,}000$ for each digit benchmark. The real-data comparison uses disjoint test patients for MRI, scenes or buildings for indoor scenes, and images for digits. Generated sample indices are fixed across methods and metrics.

\parag{Features and Preprocessing.}
FID uses frozen Inception-v3 features. Improved P/R use $k=3$, with frozen Inception-v3 for 2D and RadImageNet ResNet-50 for MRI. P/R are reported as percentages averaged over modalities. MRI intensities are clipped to $[-1,1]$, mapped to unsigned 8-bit values, and repeated across three channels. Inception uses antialiased resizing; 2D images use bilinear resizing to $299\times299$. RadImageNet uses BGR channels, resizing to $224\times224$, and normalization to $[-1,1]$.

\section{Downstream Protocol}
\label{sec:sample-provenance}
Scene predictors use $15{,}000$ updates and $3{,}000$ samples per matched-count training source. Real + Syn adds $3{,}000$ generated samples to the fixed benchmark pool. The same held-out scene splits are used within each task. Checkpoint and foreground threshold are selected on validation data in every run. Synthetic training selects the first nonempty generated masks in a fixed sequence.

\section{MRI Unconditional Generation}
\label{sec:mri-results}
\cref{tab:unconditional-mri-dense} shows that the FID advantage of AnySyn extends across MRI sequences. Pretrained adaptation lowers FID on every MR-RATE sequence and most BraTS sequences relative to training from scratch, while precision and recall show sequence-dependent tradeoffs.
\begin{table*}[!t]
\centering
\caption{Unconditional joint generation on MR-RATE and BraTS per sequence. AnySyn$^{\ddagger}$ is trained from scratch; AnySyn$^{\S}$ restricts adaptation to complete samples.}
\label{tab:unconditional-mri-dense}
\footnotesize
\setlength{\tabcolsep}{2.8pt}
\renewcommand{\arraystretch}{1.13}
\begin{tabular*}{\textwidth}{@{\extracolsep{\fill}}l*{12}{c}@{}}
\toprule
\multicolumn{13}{l}{\textbf{(a) MR-RATE}} \\
\multirow{2}{*}{Method} & \multicolumn{3}{c}{T1w} & \multicolumn{3}{c}{T2w} & \multicolumn{3}{c}{FLAIR} & \multicolumn{3}{c}{SWI} \\
\cmidrule(lr){2-4}\cmidrule(lr){5-7}\cmidrule(lr){8-10}\cmidrule(lr){11-13}
 & FID$\downarrow$ & P(\%)$\uparrow$ & R(\%)$\uparrow$ & FID$\downarrow$ & P(\%)$\uparrow$ & R(\%)$\uparrow$ & FID$\downarrow$ & P(\%)$\uparrow$ & R(\%)$\uparrow$ & FID$\downarrow$ & P(\%)$\uparrow$ & R(\%)$\uparrow$ \\
\midrule
Real data & 9.52 & 76.61 & 75.26 & 5.24 & 74.91 & 79.92 & 8.02 & 70.31 & 78.55 & 6.98 & 80.33 & 78.78 \\
\midrule
Indep.~\cite{zhao2026maisi} & 81.48 & 39.56 & 18.33 & 159.04 & 0.09 & 0.31 & 106.06 & 19.70 & 31.37 & 110.00 & 2.14 & 12.76 \\
MLD~\cite{bounoua2024multi} & 113.99 & 60.33 & 13.98 & 63.56 & 78.35 & 34.24 & 142.37 & 58.54 & 26.86 & 113.41 & 81.04 & 28.19 \\
MoPoE~\cite{sutter2021generalized} & 282.42 & 12.60 & 0.00 & 185.85 & 0.00 & 0.00 & 253.76 & 0.00 & 0.00 & 271.11 & 0.00 & 0.00 \\
MMVAE+~\cite{palumbo2023mmvae} & 256.19 & 14.31 & 0.00 & 172.20 & 0.00 & 0.00 & 231.50 & 0.00 & 0.00 & 241.99 & 0.00 & 0.00 \\
DE~\cite{rojas2025diffuse} & 261.12 & 53.95 & 0.60 & 264.00 & 1.13 & 0.40 & 284.14 & 0.10 & 0.00 & 314.05 & 0.00 & 0.16 \\
\midrule
AnySyn & 43.74 & 64.66 & 42.37 & 46.72 & 72.88 & 48.37 & 65.21 & 62.01 & 53.58 & 55.16 & 81.02 & 53.06 \\
AnySyn$^{\ddagger}$ & 64.12 & 68.79 & 28.52 & 47.43 & 76.68 & 44.39 & 86.85 & 64.28 & 43.09 & 57.51 & 82.11 & 50.22 \\
AnySyn$^{\S}$ & 44.58 & 60.38 & 40.33 & 44.65 & 72.99 & 48.05 & 66.55 & 60.27 & 51.00 & 55.84 & 79.52 & 55.76 \\
\midrule
\multicolumn{13}{l}{\textbf{(b) BraTS}} \\
\multirow{2}{*}{Method} & \multicolumn{3}{c}{T1w} & \multicolumn{3}{c}{T1ce} & \multicolumn{3}{c}{T2w} & \multicolumn{3}{c}{FLAIR} \\
\cmidrule(lr){2-4}\cmidrule(lr){5-7}\cmidrule(lr){8-10}\cmidrule(lr){11-13}
 & FID$\downarrow$ & P(\%)$\uparrow$ & R(\%)$\uparrow$ & FID$\downarrow$ & P(\%)$\uparrow$ & R(\%)$\uparrow$ & FID$\downarrow$ & P(\%)$\uparrow$ & R(\%)$\uparrow$ & FID$\downarrow$ & P(\%)$\uparrow$ & R(\%)$\uparrow$ \\
\midrule
Real data & 6.64 & 80.89 & 79.58 & 9.01 & 79.43 & 80.53 & 5.74 & 82.63 & 81.29 & 9.67 & 83.76 & 77.90 \\
\midrule
Indep.~\cite{zhao2026maisi} & 74.08 & 41.28 & 41.43 & 195.55 & 9.81 & 26.91 & 103.22 & 43.90 & 0.34 & 86.59 & 68.90 & 16.85 \\
MLD~\cite{bounoua2024multi} & 84.25 & 87.78 & 21.86 & 91.06 & 88.93 & 17.37 & 51.29 & 77.44 & 14.91 & 86.54 & 83.38 & 19.87 \\
MoPoE~\cite{sutter2021generalized} & 284.79 & 0.10 & 0.00 & 280.17 & 0.07 & 0.00 & 258.04 & 3.45 & 0.00 & 284.60 & 1.37 & 0.00 \\
MMVAE+~\cite{palumbo2023mmvae} & 246.04 & 0.00 & 0.00 & 239.62 & 0.00 & 0.01 & 211.67 & 0.22 & 0.00 & 244.42 & 0.00 & 0.00 \\
DE~\cite{rojas2025diffuse} & 198.68 & 20.09 & 1.67 & 155.99 & 33.69 & 2.29 & 83.68 & 50.39 & 7.16 & 128.40 & 47.74 & 5.78 \\
\midrule
AnySyn & 46.55 & 92.50 & 30.48 & 55.73 & 90.06 & 31.24 & 37.64 & 86.93 & 32.23 & 53.91 & 84.85 & 33.79 \\
AnySyn$^{\ddagger}$ & 59.26 & 90.68 & 27.59 & 66.08 & 89.27 & 32.93 & 36.78 & 85.95 & 31.69 & 64.46 & 85.68 & 38.66 \\
AnySyn$^{\S}$ & 46.55 & 92.50 & 30.48 & 55.73 & 90.06 & 31.24 & 37.64 & 86.93 & 32.23 & 53.91 & 84.85 & 33.79 \\
\bottomrule
\end{tabular*}

\end{table*}

\section{MRI Completion}
\label{sec:mri-completion-results}
\cref{tab:completion-mri-full} reports completion with one, two, and three missing modalities. The per-sequence results in \cref{tab:completion-mrrate-modalities,tab:completion-brats-modalities} show that Indep. M. generally achieves higher reconstruction accuracy. Scores usually decline as more modalities are missing, indicating the value of additional observed sequences. These results distinguish unconditional generation performance from conditional reconstruction accuracy.
\begin{table}[!tbp]
\centering
\caption{MRI completion with one, two, or three missing modalities, averaged over all missing subsets. AnySyn$^{\ddagger}$ is trained from scratch; AnySyn$^{\S}$ restricts adaptation to complete samples. Within each group and column, best results are \colorbox{red!25}{\textbf{bold}} with red shading, and second-best results are \textbf{bold} only. Evaluation and CoPeDiT settings are in \cref{sec:consistency,sec:additional-comparisons}.}
\label{tab:completion-mri-full}
\fontsize{8}{9.6}\selectfont
\setlength{\tabcolsep}{1.5pt}
\renewcommand{\arraystretch}{1.12}
\begin{tabular*}{\columnwidth}{@{\extracolsep{\fill}}lcccccc@{}}
\toprule
\multirow{2}{*}{Method} & \multicolumn{3}{c}{MR-RATE} & \multicolumn{3}{c}{BraTS} \\
\cmidrule(lr){2-4}\cmidrule(lr){5-7}
 & SSIM$\uparrow$ & PSNR$\uparrow$ & MCoh$\uparrow$ & SSIM$\uparrow$ & PSNR$\uparrow$ & MCoh$\uparrow$ \\
\midrule
\multicolumn{7}{l}{\textbf{1 missing modality}} \\
Indep. M.~\cite{zhao2026maisi} & \cellcolor{red!25}\textbf{0.78} & \cellcolor{red!25}\textbf{20.84} & \cellcolor{red!25}\textbf{1.01} & \cellcolor{red!25}\textbf{0.88} & \cellcolor{red!25}\textbf{23.97} & \cellcolor{red!25}\textbf{1.01} \\
MoPoE~\cite{sutter2021generalized} & 0.70 & 19.37 & 0.97 & 0.79 & 19.97 & 0.86 \\
MMVAE+~\cite{palumbo2023mmvae} & 0.67 & 18.69 & 0.95 & 0.79 & 19.85 & 0.80 \\
MLD~\cite{bounoua2024multi} & 0.74 & 19.45 & \cellcolor{red!25}\textbf{1.01} & 0.84 & 21.41 & 0.98 \\
DE~\cite{rojas2025diffuse} & 0.22 & 11.00 & 0.22 & \cellcolor{red!25}\textbf{0.88} & \textbf{23.79} & \textbf{1.00} \\
CoPeDiT~\cite{liu2026exploiting} & 0.52 & 14.37 & 0.76 & 0.65 & 11.09 & 0.02 \\
AnySyn & \textbf{0.77} & \textbf{20.11} & 0.99 & \textbf{0.86} & 22.25 & 0.99 \\
AnySyn$^{\ddagger}$ & 0.76 & 19.49 & \textbf{1.00} & \cellcolor{red!25}\textbf{0.88} & 23.28 & \textbf{1.00} \\
AnySyn$^{\S}$ & 0.76 & 19.90 & 0.98 & \textbf{0.86} & 22.25 & 0.99 \\
\midrule
\multicolumn{7}{l}{\textbf{2 missing modalities}} \\
Indep. M.~\cite{zhao2026maisi} & \cellcolor{red!25}\textbf{0.77} & \cellcolor{red!25}\textbf{20.36} & \cellcolor{red!25}\textbf{1.01} & \cellcolor{red!25}\textbf{0.87} & \cellcolor{red!25}\textbf{23.44} & \cellcolor{red!25}\textbf{1.00} \\
MoPoE~\cite{sutter2021generalized} & 0.69 & 19.23 & 0.97 & 0.79 & 19.90 & 0.85 \\
MMVAE+~\cite{palumbo2023mmvae} & 0.67 & 18.69 & 0.95 & 0.79 & 19.84 & 0.80 \\
MLD~\cite{bounoua2024multi} & 0.73 & 19.26 & \cellcolor{red!25}\textbf{1.01} & 0.84 & 21.37 & 0.98 \\
DE~\cite{rojas2025diffuse} & 0.22 & 10.94 & 0.20 & \cellcolor{red!25}\textbf{0.87} & \textbf{23.38} & \cellcolor{red!25}\textbf{1.00} \\
CoPeDiT~\cite{liu2026exploiting} & 0.55 & 14.87 & 0.72 & 0.62 & 11.16 & 0.01 \\
AnySyn & \textbf{0.75} & \textbf{19.62} & 0.99 & \textbf{0.86} & 21.92 & \textbf{0.99} \\
AnySyn$^{\ddagger}$ & \textbf{0.75} & 19.13 & \textbf{1.00} & \cellcolor{red!25}\textbf{0.87} & 22.74 & \cellcolor{red!25}\textbf{1.00} \\
AnySyn$^{\S}$ & \textbf{0.75} & 19.36 & 0.99 & \textbf{0.86} & 21.92 & \textbf{0.99} \\
\midrule
\multicolumn{7}{l}{\textbf{3 missing modalities}} \\
Indep. M.~\cite{zhao2026maisi} & \cellcolor{red!25}\textbf{0.74} & \cellcolor{red!25}\textbf{19.47} & \cellcolor{red!25}\textbf{1.02} & \cellcolor{red!25}\textbf{0.86} & \textbf{22.46} & \cellcolor{red!25}\textbf{1.00} \\
MoPoE~\cite{sutter2021generalized} & 0.69 & \textbf{18.96} & 0.97 & 0.78 & 19.70 & 0.81 \\
MMVAE+~\cite{palumbo2023mmvae} & 0.67 & 18.69 & 0.96 & 0.79 & 19.85 & 0.81 \\
MLD~\cite{bounoua2024multi} & \textbf{0.72} & 18.87 & \textbf{1.01} & 0.83 & 21.18 & 0.98 \\
DE~\cite{rojas2025diffuse} & 0.22 & 10.92 & 0.16 & \textbf{0.85} & \cellcolor{red!25}\textbf{22.56} & \cellcolor{red!25}\textbf{1.00} \\
CoPeDiT~\cite{liu2026exploiting} & 0.52 & 15.13 & 0.64 & 0.64 & 11.11 & 0.00 \\
AnySyn & \textbf{0.72} & 18.64 & 0.97 & 0.84 & 21.23 & \textbf{0.99} \\
AnySyn$^{\ddagger}$ & \textbf{0.72} & 18.15 & 1.00 & \textbf{0.85} & 21.59 & \cellcolor{red!25}\textbf{1.00} \\
AnySyn$^{\S}$ & 0.71 & 18.41 & 0.97 & 0.84 & 21.23 & \textbf{0.99} \\
\bottomrule
\end{tabular*}

\end{table}

\begin{table*}[!t]
\centering
\caption{MR-RATE completion results per sequence. SSIM and PSNR (dB) are averaged over all subsets in which the target sequence is missing.}
\label{tab:completion-mrrate-modalities}
\fontsize{8}{9.6}\selectfont
\setlength{\tabcolsep}{3pt}
\renewcommand{\arraystretch}{1.10}
\begin{tabular*}{\textwidth}{@{\extracolsep{\fill}}l*{8}{c}@{}}
\toprule
\multirow{2}{*}{Method} & \multicolumn{2}{c}{T1w} & \multicolumn{2}{c}{T2w} & \multicolumn{2}{c}{FLAIR} & \multicolumn{2}{c}{SWI} \\
\cmidrule(lr){2-3}\cmidrule(lr){4-5}\cmidrule(lr){6-7}\cmidrule(lr){8-9}
 & SSIM$\uparrow$ & PSNR$\uparrow$ & SSIM$\uparrow$ & PSNR$\uparrow$ & SSIM$\uparrow$ & PSNR$\uparrow$ & SSIM$\uparrow$ & PSNR$\uparrow$ \\
\midrule
\multicolumn{9}{l}{\textbf{1 missing modality}} \\
Indep. M.~\cite{zhao2026maisi} & 0.73 & 19.21 & 0.77 & 20.66 & 0.80 & 21.08 & 0.82 & 22.42 \\
MoPoE~\cite{sutter2021generalized} & 0.66 & 18.33 & 0.69 & 18.99 & 0.69 & 19.21 & 0.77 & 20.93 \\
MMVAE+~\cite{palumbo2023mmvae} & 0.62 & 17.40 & 0.67 & 18.45 & 0.66 & 18.75 & 0.74 & 20.16 \\
MLD~\cite{bounoua2024multi} & 0.69 & 17.80 & 0.71 & 18.99 & 0.75 & 19.66 & 0.80 & 21.36 \\
DE~\cite{rojas2025diffuse} & 0.27 & 11.15 & 0.22 & 12.23 & 0.22 & 11.55 & 0.16 & 9.08 \\
CoPeDiT~\cite{liu2026exploiting} & 0.48 & 14.04 & 0.52 & 15.08 & 0.52 & 14.39 & 0.57 & 13.96 \\
AnySyn & 0.71 & 18.36 & 0.76 & 20.26 & 0.79 & 20.51 & 0.80 & 21.29 \\
AnySyn$^{\ddagger}$ & 0.72 & 18.49 & 0.76 & 20.08 & 0.77 & 19.50 & 0.78 & 19.90 \\
AnySyn$^{\S}$ & 0.72 & 18.40 & 0.75 & 20.03 & 0.78 & 20.23 & 0.80 & 20.94 \\
\midrule
\multicolumn{9}{l}{\textbf{2 missing modalities}} \\
Indep. M.~\cite{zhao2026maisi} & 0.72 & 18.65 & 0.75 & 20.12 & 0.78 & 20.57 & 0.81 & 22.08 \\
MoPoE~\cite{sutter2021generalized} & 0.65 & 18.12 & 0.68 & 18.85 & 0.68 & 19.11 & 0.76 & 20.84 \\
MMVAE+~\cite{palumbo2023mmvae} & 0.62 & 17.39 & 0.67 & 18.44 & 0.66 & 18.76 & 0.74 & 20.15 \\
MLD~\cite{bounoua2024multi} & 0.68 & 17.52 & 0.71 & 18.81 & 0.74 & 19.48 & 0.79 & 21.24 \\
DE~\cite{rojas2025diffuse} & 0.26 & 11.11 & 0.23 & 12.16 & 0.21 & 11.41 & 0.16 & 9.09 \\
CoPeDiT~\cite{liu2026exploiting} & 0.51 & 14.60 & 0.54 & 15.50 & 0.56 & 14.96 & 0.58 & 14.41 \\
AnySyn & 0.70 & 17.76 & 0.75 & 19.85 & 0.76 & 19.73 & 0.80 & 21.14 \\
AnySyn$^{\ddagger}$ & 0.69 & 17.37 & 0.75 & 19.53 & 0.75 & 18.57 & 0.80 & 21.03 \\
AnySyn$^{\S}$ & 0.70 & 17.89 & 0.74 & 19.59 & 0.76 & 19.47 & 0.78 & 20.50 \\
\midrule
\multicolumn{9}{l}{\textbf{3 missing modalities}} \\
Indep. M.~\cite{zhao2026maisi} & 0.68 & 17.63 & 0.72 & 19.17 & 0.75 & 19.68 & 0.79 & 21.41 \\
MoPoE~\cite{sutter2021generalized} & 0.64 & 17.73 & 0.67 & 18.57 & 0.67 & 18.91 & 0.76 & 20.63 \\
MMVAE+~\cite{palumbo2023mmvae} & 0.62 & 17.40 & 0.67 & 18.44 & 0.66 & 18.76 & 0.74 & 20.16 \\
MLD~\cite{bounoua2024multi} & 0.66 & 17.01 & 0.70 & 18.48 & 0.73 & 19.09 & 0.78 & 20.90 \\
DE~\cite{rojas2025diffuse} & 0.25 & 11.01 & 0.27 & 12.10 & 0.20 & 11.42 & 0.16 & 9.13 \\
CoPeDiT~\cite{liu2026exploiting} & 0.46 & 14.69 & 0.51 & 15.79 & 0.53 & 15.43 & 0.56 & 14.61 \\
AnySyn & 0.65 & 16.62 & 0.71 & 18.86 & 0.72 & 18.64 & 0.78 & 20.43 \\
AnySyn$^{\ddagger}$ & 0.65 & 15.97 & 0.71 & 18.43 & 0.71 & 17.52 & 0.79 & 20.66 \\
AnySyn$^{\S}$ & 0.65 & 16.73 & 0.71 & 18.64 & 0.72 & 18.44 & 0.76 & 19.81 \\
\bottomrule
\end{tabular*}
\end{table*}

\begin{table*}[!t]
\centering
\caption{BraTS completion results per sequence. SSIM and PSNR (dB) are averaged over all subsets in which the target sequence is missing. CoPeDiT settings are in \cref{sec:additional-comparisons}.}
\label{tab:completion-brats-modalities}
\fontsize{8}{9.6}\selectfont
\setlength{\tabcolsep}{3pt}
\renewcommand{\arraystretch}{1.10}
\begin{tabular*}{\textwidth}{@{\extracolsep{\fill}}l*{8}{c}@{}}
\toprule
\multirow{2}{*}{Method} & \multicolumn{2}{c}{T1w} & \multicolumn{2}{c}{T1ce} & \multicolumn{2}{c}{T2w} & \multicolumn{2}{c}{FLAIR} \\
\cmidrule(lr){2-3}\cmidrule(lr){4-5}\cmidrule(lr){6-7}\cmidrule(lr){8-9}
 & SSIM$\uparrow$ & PSNR$\uparrow$ & SSIM$\uparrow$ & PSNR$\uparrow$ & SSIM$\uparrow$ & PSNR$\uparrow$ & SSIM$\uparrow$ & PSNR$\uparrow$ \\
\midrule
\multicolumn{9}{l}{\textbf{1 missing modality}} \\
Indep. M.~\cite{zhao2026maisi} & 0.92 & 25.40 & 0.89 & 24.05 & 0.85 & 23.23 & 0.86 & 23.19 \\
MoPoE~\cite{sutter2021generalized} & 0.82 & 20.61 & 0.80 & 20.25 & 0.76 & 19.46 & 0.78 & 19.54 \\
MMVAE+~\cite{palumbo2023mmvae} & 0.81 & 20.10 & 0.79 & 19.69 & 0.77 & 19.92 & 0.78 & 19.67 \\
MLD~\cite{bounoua2024multi} & 0.86 & 22.13 & 0.84 & 21.53 & 0.81 & 20.98 & 0.83 & 20.99 \\
DE~\cite{rojas2025diffuse} & 0.90 & 24.45 & 0.89 & 24.11 & 0.85 & 23.40 & 0.86 & 23.20 \\
CoPeDiT~\cite{liu2026exploiting} & 0.64 & 10.13 & 0.64 & 10.33 & 0.66 & 12.71 & 0.65 & 11.18 \\
AnySyn & 0.90 & 23.59 & 0.86 & 22.03 & 0.83 & 21.39 & 0.85 & 22.00 \\
AnySyn$^{\ddagger}$ & 0.92 & 24.92 & 0.89 & 23.53 & 0.84 & 22.45 & 0.86 & 22.23 \\
AnySyn$^{\S}$ & 0.90 & 23.59 & 0.86 & 22.03 & 0.83 & 21.39 & 0.85 & 22.00 \\
\midrule
\multicolumn{9}{l}{\textbf{2 missing modalities}} \\
Indep. M.~\cite{zhao2026maisi} & 0.91 & 24.70 & 0.88 & 23.59 & 0.85 & 22.76 & 0.85 & 22.70 \\
MoPoE~\cite{sutter2021generalized} & 0.81 & 20.50 & 0.80 & 20.16 & 0.76 & 19.42 & 0.77 & 19.50 \\
MMVAE+~\cite{palumbo2023mmvae} & 0.81 & 20.10 & 0.79 & 19.69 & 0.77 & 19.92 & 0.78 & 19.66 \\
MLD~\cite{bounoua2024multi} & 0.86 & 22.08 & 0.84 & 21.45 & 0.82 & 20.95 & 0.82 & 20.99 \\
DE~\cite{rojas2025diffuse} & 0.89 & 23.93 & 0.88 & 23.68 & 0.85 & 23.11 & 0.85 & 22.78 \\
CoPeDiT~\cite{liu2026exploiting} & 0.61 & 10.20 & 0.61 & 10.40 & 0.62 & 12.79 & 0.62 & 11.26 \\
AnySyn & 0.89 & 23.07 & 0.86 & 21.95 & 0.82 & 20.98 & 0.85 & 21.68 \\
AnySyn$^{\ddagger}$ & 0.90 & 23.88 & 0.88 & 22.98 & 0.84 & 22.14 & 0.85 & 21.94 \\
AnySyn$^{\S}$ & 0.89 & 23.07 & 0.86 & 21.95 & 0.82 & 20.98 & 0.85 & 21.68 \\
\midrule
\multicolumn{9}{l}{\textbf{3 missing modalities}} \\
Indep. M.~\cite{zhao2026maisi} & 0.89 & 23.51 & 0.86 & 22.67 & 0.83 & 21.83 & 0.84 & 21.82 \\
MoPoE~\cite{sutter2021generalized} & 0.81 & 20.20 & 0.79 & 19.92 & 0.76 & 19.32 & 0.77 & 19.35 \\
MMVAE+~\cite{palumbo2023mmvae} & 0.81 & 20.10 & 0.79 & 19.68 & 0.77 & 19.93 & 0.78 & 19.67 \\
MLD~\cite{bounoua2024multi} & 0.86 & 21.88 & 0.84 & 21.24 & 0.81 & 20.84 & 0.82 & 20.74 \\
DE~\cite{rojas2025diffuse} & 0.87 & 22.86 & 0.87 & 22.82 & 0.83 & 22.53 & 0.84 & 22.04 \\
CoPeDiT~\cite{liu2026exploiting} & 0.63 & 10.15 & 0.63 & 10.35 & 0.65 & 12.73 & 0.64 & 11.20 \\
AnySyn & 0.87 & 22.26 & 0.85 & 21.37 & 0.81 & 20.51 & 0.83 & 20.77 \\
AnySyn$^{\ddagger}$ & 0.88 & 22.62 & 0.86 & 21.82 & 0.82 & 21.17 & 0.83 & 20.74 \\
AnySyn$^{\S}$ & 0.87 & 22.26 & 0.85 & 21.37 & 0.81 & 20.51 & 0.83 & 20.77 \\
\bottomrule
\end{tabular*}
\end{table*}

\section{Additional Comparisons}
\label{sec:additional-comparisons}
\paragraph{CoPeDiT.}
CoPeDiT MR-RATE uses $20{,}000$ updates per stage and bfloat16 in stage II. On BraTS, the stage-I tokenizer collapsed in two training runs. In the second run, validation reconstruction PSNR fell from $25.79$ at step $2{,}000$ to $11.13$ at step $4{,}000$, alongside lower discriminator loss and higher codebook loss. A possible explanation for this instability is an imbalance in adversarial tokenizer training, as discriminator loss falls while reconstruction and codebook loss deteriorate. The resulting degradation in representations may limit the second-stage generator on BraTS. For one or two missing modalities, the stage-II models complete $20{,}000$ updates with gradient scaling disabled, retaining the same tokenizer. Training uses FP32 throughout for one missing modality. For two missing modalities, it uses bfloat16 for $11{,}000$ updates followed by FP32 for $9{,}000$ updates. Reconstruction and cross-modal consistency remain weak. MCoh uses $192$ completed samples per observed subset in batches of $64$, averaged over frozen matcher seeds 0-2.

\parag{DE Sampling Grids.}
\cref{tab:de-rho-unconditional,tab:de-rho-completion,tab:de-grid-transfer} compare linear and $\rho=7$ time grids for the same checkpoints. Training adjustments and grid selection are described in \cref{sec:table-protocol-notes}.
\begin{table*}[!t]
\centering
\caption{DE~\cite{rojas2025diffuse} completion under the linear and $\rho=7$ time grids, shown as linear / $\rho=7$. Reconstruction and Coh use $2{,}320$ MR-RATE, $240$ BraTS, $1{,}000$ scene, or $2{,}000$ digit samples per subset.}
\label{tab:de-rho-completion}
\footnotesize
\setlength{\tabcolsep}{2pt}
\begin{tabular*}{\textwidth}{@{\extracolsep{\fill}}llcccccc@{}}
\toprule
Benchmark & Missing & SSIM$\uparrow$ & PSNR$\uparrow$ & $\delta_1\uparrow$ & mAE$\downarrow$ & Coh(\%)$\uparrow$ & MCoh$\uparrow$ \\
\midrule
MR-RATE & 1 & 0.22 / 0.22 & 11.00 / 11.07 & --- & --- & --- & 0.22 / 0.22 \\
 & 2 & 0.22 / 0.21 & 10.94 / 11.00 & --- & --- & --- & 0.20 / 0.20 \\
 & 3 & 0.22 / 0.22 & 10.92 / 10.97 & --- & --- & --- & 0.16 / 0.16 \\
\midrule
BraTS & 1 & 0.88 / 0.87 & 23.79 / 23.51 & --- & --- & --- & 1.00 / 1.00 \\
 & 2 & 0.87 / 0.86 & 23.38 / 23.07 & --- & --- & --- & 1.00 / 1.00 \\
 & 3 & 0.85 / 0.85 & 22.56 / 22.22 & --- & --- & --- & 1.00 / 1.00 \\
\midrule
Hypersim & 1 & 0.48 / 0.48 & 13.50 / 13.44 & 0.11 / 0.32 & 57.07 / 31.32 & --- & 0.75 / 1.07 \\
 & 2 & 0.45 / 0.46 & 13.01 / 12.96 & 0.11 / 0.29 & 57.81 / 34.34 & --- & 0.76 / 1.06 \\
 & 3 & 0.41 / 0.41 & 12.29 / 11.25 & 0.11 / 0.26 & 59.77 / 41.59 & --- & 0.76 / 1.04 \\
\midrule
Taskonomy & 1 & 0.43 / 0.42 & 11.50 / 11.44 & 0.10 / 0.86 & 39.06 / 12.09 & --- & 0.60 / 0.96 \\
 & 2 & 0.43 / 0.42 & 11.43 / 11.38 & 0.10 / 0.72 & 38.91 / 14.03 & --- & 0.61 / 0.96 \\
 & 3 & 0.41 / 0.40 & 11.19 / 11.13 & 0.10 / 0.56 & 41.93 / 22.40 & --- & 0.62 / 0.93 \\
\midrule
PolyMNIST & 1 & --- & --- & --- & --- & 14.33 / 40.67 & 0.04 / 0.38 \\
 & 2 & --- & --- & --- & --- & 14.28 / 39.00 & 0.04 / 0.38 \\
 & 3 & --- & --- & --- & --- & 13.77 / 34.90 & 0.04 / 0.34 \\
\midrule
AlignMNIST & 1 & --- & --- & --- & --- & 9.60 / 98.49 & 0.22 / 0.99 \\
 & 2 & --- & --- & --- & --- & 9.61 / 98.57 & 0.21 / 0.99 \\
 & 3 & --- & --- & --- & --- & 9.62 / 98.56 & 0.21 / 0.99 \\
\bottomrule
\end{tabular*}

\end{table*}

\begin{table*}[!t]
\centering
\caption{DE~\cite{rojas2025diffuse} unconditional generation of the same checkpoints under the linear and $\rho=7$ time grids. Coh applies to digits only.}
\label{tab:de-rho-unconditional}
\footnotesize
\begin{tabular*}{\textwidth}{@{\extracolsep{\fill}}llccccc@{}}
\toprule
Benchmark & Grid & FID$\downarrow$ & P(\%)$\uparrow$ & R(\%)$\uparrow$ & Coh(\%)$\uparrow$ & MCoh$\uparrow$ \\
\midrule
MR-RATE & Linear & 280.83 & 13.80 & 0.29 & --- & 0.07 \\
MR-RATE & $\rho=7$ & 282.32 & 12.62 & 0.23 & --- & 0.07 \\
BraTS & Linear & 141.69 & 37.98 & 4.23 & --- & 0.97 \\
BraTS & $\rho=7$ & 150.24 & 36.00 & 2.90 & --- & 0.97 \\
Hypersim & Linear & 259.54 & 5.58 & 4.35 & --- & 0.60 \\
Hypersim & $\rho=7$ & 192.03 & 1.58 & 14.38 & --- & 0.89 \\
Taskonomy & Linear & 237.01 & 0.45 & 3.29 & --- & 0.50 \\
Taskonomy & $\rho=7$ & 104.42 & 7.54 & 21.64 & --- & 0.83 \\
PolyMNIST & Linear & 351.44 & 0.00 & 0.00 & 0.04 & 0.01 \\
PolyMNIST & $\rho=7$ & 31.78 & 62.06 & 51.16 & 3.14 & 0.22 \\
AlignMNIST & Linear & 420.13 & 0.00 & 0.00 & 99.90 & 0.03 \\
AlignMNIST & $\rho=7$ & 51.47 & 13.36 & 48.65 & 57.78 & 0.97 \\
\bottomrule
\end{tabular*}

\end{table*}

\begin{table*}[!t]
\centering
\caption{DE~\cite{rojas2025diffuse} downstream and cross-dataset results under both time grids. Predictor settings are in \cref{sec:sample-provenance}.}
\label{tab:de-grid-transfer}
\footnotesize
\begin{tabular*}{\textwidth}{@{\extracolsep{\fill}}llcccc@{}}
\toprule
 & & \multicolumn{2}{c}{Syn} & \multicolumn{2}{c}{Real + Syn} \\
Benchmark & Grid & $\delta_1\uparrow$ & mAE$\downarrow$ & $\delta_1\uparrow$ & mAE$\downarrow$ \\
\midrule
Hypersim & Linear & 0.15 & 54.71 & 0.25 & 44.46 \\
Hypersim & $\rho=7$ & 0.25 & 47.45 & 0.26 & 42.68 \\
Taskonomy & Linear & 0.10 & 40.84 & 0.48 & 23.68 \\
Taskonomy & $\rho=7$ & 0.40 & 30.69 & 0.49 & 23.39 \\
\bottomrule
\end{tabular*}
\begin{tabular*}{\textwidth}{@{\extracolsep{\fill}}llccc@{}}
\toprule
Source and withheld target & Grid & SSIM$\uparrow$ & PSNR$\uparrow$ & MCoh$\uparrow$ \\
\midrule
MR-RATE (FLAIR) & Linear & 0.48 & 14.24 & 0.18 \\
MR-RATE (FLAIR) & $\rho=7$ & 0.53 & 14.71 & 0.19 \\
BraTS (T2w) & Linear & 0.13 & 7.99 & 0.20 \\
BraTS (T2w) & $\rho=7$ & 0.13 & 8.08 & 0.21 \\
\bottomrule
\end{tabular*}

\end{table*}

\parag{2D Benchmarks.}
\cref{tab:2d-full-main} provides the full results corresponding to \mainref{fig:2d-results}. Panel (a) of the figure plots FID and scene MCoh or digit Coh from the unconditional results. Panel (b) plots RGB SSIM and digit Coh from the completion rows with two missing modalities. Dataset and evaluation settings are given in \cref{sec:2d-data-settings,sec:consistency,sec:metric-sensitivity}.
\begin{table*}[!t]
\centering
\caption{Full results on the four 2D benchmarks. (a) Unconditional generation. FID, precision (P), and recall (R) are averaged over modalities. (b) Completion, grouped by the number of missing modalities. SSIM and PSNR evaluate RGB, $\delta_1$ evaluates depth, and mAE (degrees) evaluates surface normals. P, R, and Coh are percentages. Best generator results, including ties, are \textbf{bold}.}
\label{tab:2d-full-main}
\fontsize{7}{9.2}\selectfont
\setlength{\tabcolsep}{1.5pt}
\renewcommand{\arraystretch}{1.08}
\begin{tabular*}{\textwidth}{@{\extracolsep{\fill}}l*{16}{c}@{}}
\toprule
\multicolumn{17}{l}{\textbf{(a) Unconditional generation}} \\
Method & \multicolumn{4}{c}{Hypersim} & \multicolumn{4}{c}{Taskonomy} & \multicolumn{4}{c}{PolyMNIST} & \multicolumn{4}{c}{AlignMNIST} \\
\cmidrule(lr){2-5}\cmidrule(lr){6-9}\cmidrule(lr){10-13}\cmidrule(lr){14-17}
 & FID$\downarrow$ & P$\uparrow$ & R$\uparrow$ & MCoh$\uparrow$ & FID$\downarrow$ & P$\uparrow$ & R$\uparrow$ & MCoh$\uparrow$ & FID$\downarrow$ & P$\uparrow$ & R$\uparrow$ & Coh$\uparrow$ & FID$\downarrow$ & P$\uparrow$ & R$\uparrow$ & Coh$\uparrow$ \\
\midrule
Real data & 101.87 & 8.05 & 14.45 & 1.00 & 41.01 & 40.79 & 37.53 & 1.00 & 3.38 & 78.00 & 77.31 & 85.04 & 2.79 & 82.92 & 82.52 & 99.18 \\
\midrule
Indep.~\cite{rombach2022high} & 124.70 & 3.85 & \textbf{16.43} & 0.00 & 73.69 & 26.64 & \textbf{25.45} & 0.00 & 22.93 & 72.74 & \textbf{57.72} & 0.08 & 8.50 & 75.66 & \textbf{68.45} & 0.16 \\
MLD~\cite{bounoua2024multi} & 146.11 & 1.83 & 7.08 & 0.84 & 86.71 & 19.55 & 14.71 & \textbf{0.88} & 26.83 & 65.88 & 42.58 & 42.20 & \textbf{7.55} & \textbf{76.50} & 68.22 & 81.80 \\
DE~\cite{rojas2025diffuse} & 192.03 & 1.58 & 14.38 & 0.89 & 104.42 & 7.54 & 21.64 & 0.83 & 31.78 & 62.06 & 51.16 & 3.14 & 51.47 & 13.36 & 48.65 & 57.78 \\
\midrule
AnySyn & \textbf{103.56} & \textbf{5.08} & 10.62 & \textbf{0.92} & \textbf{58.30} & \textbf{27.18} & 19.78 & 0.85 & \textbf{20.86} & \textbf{72.86} & 56.06 & \textbf{44.20} & 7.99 & 75.90 & 67.82 & \textbf{84.50} \\
\bottomrule
\end{tabular*}
\par\vspace{7pt}
\begin{tabular*}{\textwidth}{@{\extracolsep{\fill}}l*{12}{c}@{}}
\toprule
\multicolumn{13}{l}{\textbf{(b) Completion}} \\
Method & \multicolumn{5}{c}{Hypersim} & \multicolumn{5}{c}{Taskonomy} & PolyMNIST & AlignMNIST \\
\cmidrule(lr){2-6}\cmidrule(lr){7-11}\cmidrule(lr){12-12}\cmidrule(lr){13-13}
 & SSIM$\uparrow$ & PSNR$\uparrow$ & $\delta_1\uparrow$ & mAE$\downarrow$ & MCoh$\uparrow$ & SSIM$\uparrow$ & PSNR$\uparrow$ & $\delta_1\uparrow$ & mAE$\downarrow$ & MCoh$\uparrow$ & Coh$\uparrow$ & Coh$\uparrow$ \\
\midrule
\multicolumn{13}{l}{\textbf{1 missing modality}} \\
Indep. M.~\cite{rombach2022high} & 0.47 & 12.54 & 0.29 & 33.31 & 1.05 & 0.46 & 11.73 & 0.86 & 15.40 & 0.96 & 76.40 & \textbf{99.00} \\
MLD~\cite{bounoua2024multi} & 0.49 & 13.57 & 0.27 & 32.92 & 1.05 & 0.47 & 11.96 & 0.93 & \textbf{11.64} & \textbf{0.99} & 83.50 & \textbf{99.00} \\
DE~\cite{rojas2025diffuse} & 0.48 & 13.44 & \textbf{0.32} & \textbf{31.32} & \textbf{1.07} & 0.42 & 11.44 & 0.86 & 12.09 & 0.96 & 40.67 & 98.49 \\
AnySyn & \textbf{0.55} & \textbf{13.72} & 0.22 & 38.35 & 1.06 & \textbf{0.53} & \textbf{12.47} & \textbf{0.95} & 14.25 & \textbf{0.99} & \textbf{87.50} & 98.90 \\
\midrule
\multicolumn{13}{l}{\textbf{2 missing modalities}} \\
Indep. M.~\cite{rombach2022high} & 0.46 & 12.27 & 0.27 & 37.01 & 1.04 & 0.46 & 11.63 & 0.72 & 17.43 & 0.95 & 81.80 & 98.90 \\
MLD~\cite{bounoua2024multi} & 0.46 & 12.74 & 0.23 & 37.71 & 1.00 & 0.47 & 11.82 & 0.77 & 14.58 & \textbf{0.99} & 81.30 & \textbf{99.00} \\
DE~\cite{rojas2025diffuse} & 0.46 & \textbf{12.96} & \textbf{0.29} & \textbf{34.34} & \textbf{1.06} & 0.42 & 11.38 & 0.72 & \textbf{14.03} & 0.96 & 39.00 & 98.57 \\
AnySyn & \textbf{0.52} & 12.87 & 0.24 & 41.68 & 0.99 & \textbf{0.53} & \textbf{12.54} & \textbf{0.80} & 19.58 & 0.97 & \textbf{85.90} & 98.90 \\
\midrule
\multicolumn{13}{l}{\textbf{3 missing modalities}} \\
Indep. M.~\cite{rombach2022high} & 0.44 & 11.98 & 0.25 & 42.16 & 1.01 & 0.46 & 11.52 & 0.57 & 23.37 & \textbf{0.93} & 81.40 & \textbf{98.90} \\
MLD~\cite{bounoua2024multi} & 0.42 & 11.99 & 0.23 & 45.84 & 0.86 & 0.46 & 11.65 & 0.55 & 26.43 & 0.91 & \textbf{83.60} & \textbf{98.90} \\
DE~\cite{rojas2025diffuse} & 0.41 & 11.25 & \textbf{0.26} & \textbf{41.59} & \textbf{1.04} & 0.40 & 11.13 & 0.56 & \textbf{22.40} & \textbf{0.93} & 34.90 & 98.56 \\
AnySyn & \textbf{0.49} & \textbf{12.11} & 0.23 & 46.54 & 0.87 & \textbf{0.53} & \textbf{12.50} & \textbf{0.58} & 30.56 & 0.86 & 82.30 & \textbf{98.90} \\
\bottomrule
\end{tabular*}
\end{table*}

\begin{figure*}[p]
\centering
\includegraphics[width=\textwidth]{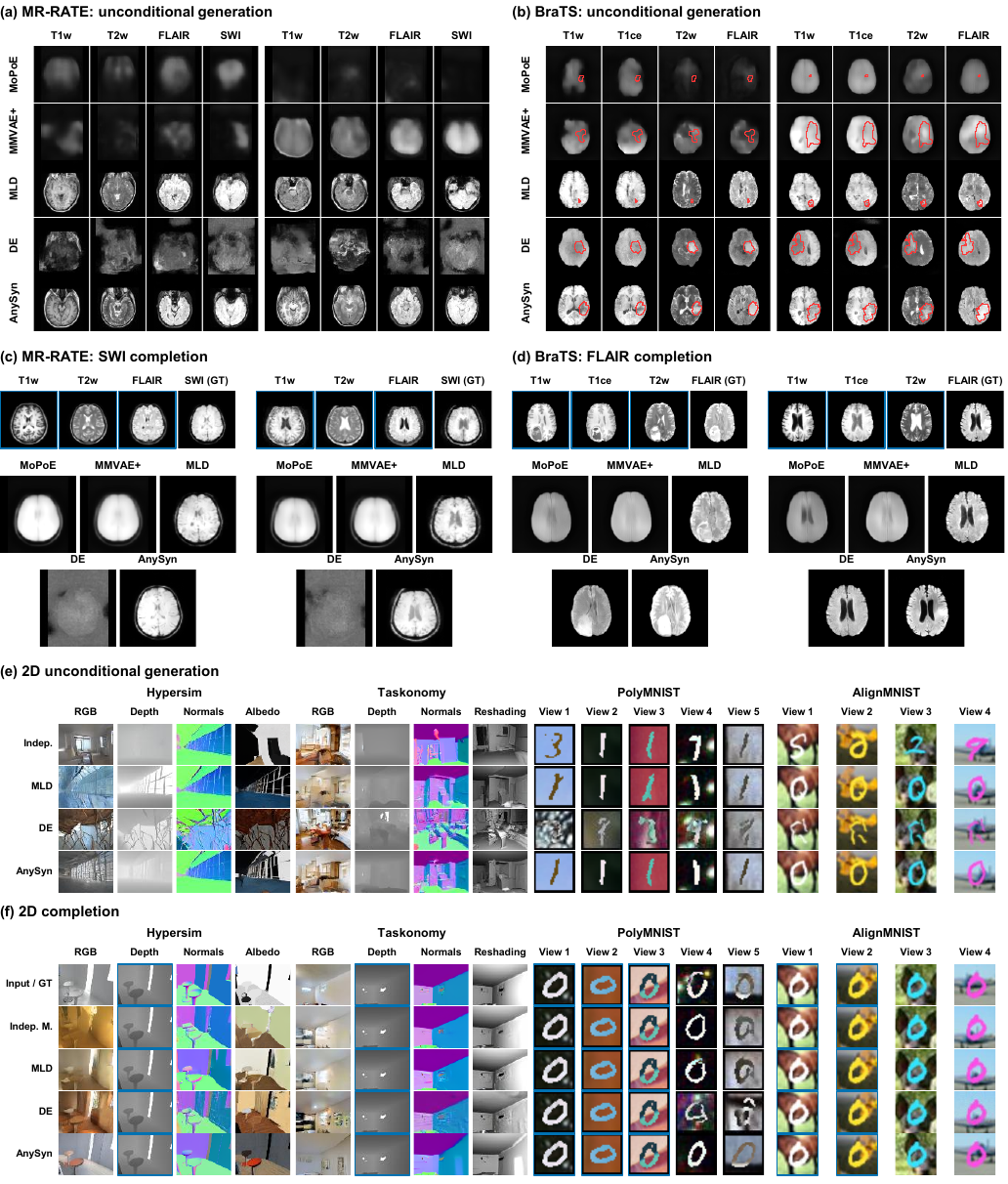}
\caption{Additional MRI and 2D synthesis examples. (a, b) Unconditional MR-RATE and BraTS generation. (c, d) SWI and FLAIR completion on MR-RATE and BraTS. (e, f) 2D generation and completion. Blue outlines mark observed inputs, and GT denotes paired ground truth for completion. Red boundaries show the paired whole-tumor masks.}
\label{fig:additional-synthesis}
\end{figure*}

\parag{Additional Examples.}
\cref{fig:additional-synthesis} shows additional MRI and 2D synthesis examples in the format of \mainref{fig:mri-qualitative}.

\section{Computational Cost}
\label{sec:computational-cost}
\cref{tab:cost-brats} reports model size, training cost, and inference cost on BraTS, measured on AMD Instinct MI250X GPUs. AnySyn reuses the pretrained backbone and trains only the modality attention layers, which hold $5.79$M of its $186.29$M generator parameters. Its training therefore takes about half the GPU hours of AnySyn$^{\ddagger}$, which trains the same architecture from scratch. MLD and DE match the forward FLOPs of AnySyn, but they train much larger generators and take more GPU hours. At inference, the modality attention layers add little computation to the backbone, so generation with AnySyn costs about as much as Indep. Completion costs more, since each sampling step is evaluated twice and guidance adds a backward pass.
\begin{table}[!t]
\centering
\caption{Model size, training cost, and inference cost on MRI (4 modalities). Parameters are in millions and exclude the shared MAISI-v2 autoencoder. The CoPeDiT row sums its three denoisers. All runs use AMD Instinct MI250X GPUs, which have two GPU dies each. Training GPU hours are counted per die. The Indep. and Indep. M. rows give the cost of training from scratch. Inference uses batch size one on one die and includes encoding, all sampling steps, and decoding. Generation produces all four modalities, and completion is averaged over the $14$ observed subsets. Peak memory is the larger of the two tasks. The modality attention row is the part of AnySyn spent in these layers, measured by bypassing them in the same runs.}
\label{tab:cost-brats}
\fontsize{7}{8.4}\selectfont
\setlength{\tabcolsep}{1pt}
\renewcommand{\arraystretch}{1.12}
\begin{tabular*}{\columnwidth}{@{\extracolsep{\fill}}lcccccc@{}}
\toprule
\multirow{2}{*}{Method} & \multicolumn{2}{c}{Parameters (M)} & Training & Generation & Completion & Peak \\
\cmidrule(lr){2-3}
 & Total & Trainable & GPU h & TFLOPs & TFLOPs & GB \\
\midrule
Indep.~\cite{zhao2026maisi} & 180.50 & 180.50 & 309.52 & 142.33 & --- & 10.81 \\
Indep. M.~\cite{zhao2026maisi} & 185.11 & 185.11 & 314.31 & --- & 127.28 & 10.85 \\
MLD~\cite{bounoua2024multi} & 773.23 & 773.23 & 783.86 & 144.73 & 380.79 & 16.28 \\
MoPoE~\cite{sutter2021generalized} & 30.32 & 30.32 & 38.10 & 61.08 & 44.83 & 10.20 \\
MMVAE+~\cite{palumbo2023mmvae} & 11.73 & 11.73 & 22.68 & 61.08 & 44.83 & 10.12 \\
DE~\cite{rojas2025diffuse} & 1635.59 & 1635.59 & 311.98 & 341.49 & 325.24 & 16.73 \\
CoPeDiT~\cite{liu2026exploiting} & 522.70 & 522.70 & 6562.81 & --- & 314.08 & 10.72 \\
\midrule
AnySyn & 186.29 & 5.79 & 168.36 & 146.70 & 390.06 & 10.86 \\
\quad Modality attention & 5.79 & 5.79 & --- & 4.37 & 17.67 & --- \\
AnySyn$^{\ddagger}$ & 186.29 & 186.29 & 343.99 & 146.70 & 390.06 & 11.60 \\
\bottomrule
\end{tabular*}
\end{table}

\ifdefined\supplementonly
\clearpage
{
    \small
    \expandafter\AnySynBibliography\expandafter{\AnySynBibFiles,hintbib/supplement}
}
\fi

\end{document}